\documentclass[11pt]{article}
\usepackage[table]{xcolor}
\usepackage{acl} %
\usepackage{booktabs}
\usepackage{float}
\usepackage{multirow}

\usepackage{adjustbox}

\usepackage{times}
\usepackage{latexsym}

\usepackage[T1]{fontenc}

\usepackage[utf8]{inputenc}
\usepackage{amsmath} 
\usepackage{microtype}

\usepackage{inconsolata}

\usepackage{graphicx}

\usepackage{enumitem}
\setlist{nosep}

\title{Revisiting and Expanding Circuit Overlap Metrics via a Compositional Penguins Task} %

\author{
 \textbf{Daniel Palamarchuk},
 \textbf{Zhongzheng Xu},
 \textbf{Sarah Wiegreffe}
\\
\\
University of Maryland, College Park
\\
    \texttt{\{dpalam,zxu169,sarahwie\}@umd.edu}
}

\begin{document}
\maketitle

\begin{abstract}
Understanding whether large language models (LLMs) reuse circuit components/mechanisms across tasks is a central question in mechanistic interpretability. However, circuit overlap does not always predict the ability for one task to perform another, known as cross-task faithfulness (CTF), and comparisons across disparate tasks obscure whether this discrepancy reflects differences between task families, between tasks within a family, or variants of the same task. We introduce a novel penguin tracking benchmark spanning two task families, four tasks, and 144 minimum-difference variants to study circuit reuse under controlled task variation. We extend overlap metrics to include importance-weighted and unweighted intersection-over-union (IoU), recall, and Graph Edit Distance (GED). Directed and weighted metrics correlate more with CTF when comparing task variants, while IoU and GED are indistinguishable. Localized comparisons reveal components responsible for cross-task performance that whole-circuit overlap and CTF hide. Task-level differences, such as output format and entity tracking direction, alter early and late-layer overlap, with cross-circuit stitching identifying which layer-specific components causally impact cross-task performance. Together, these findings highlight the value of controlled task variation and localized, importance-aware circuit comparisons for understanding cross-task mechanism reuse.
\footnote{
Data and code are available at REDACTED.
}
\end{abstract}

\begin{figure*}
    \centering
    \includegraphics[width=\textwidth]{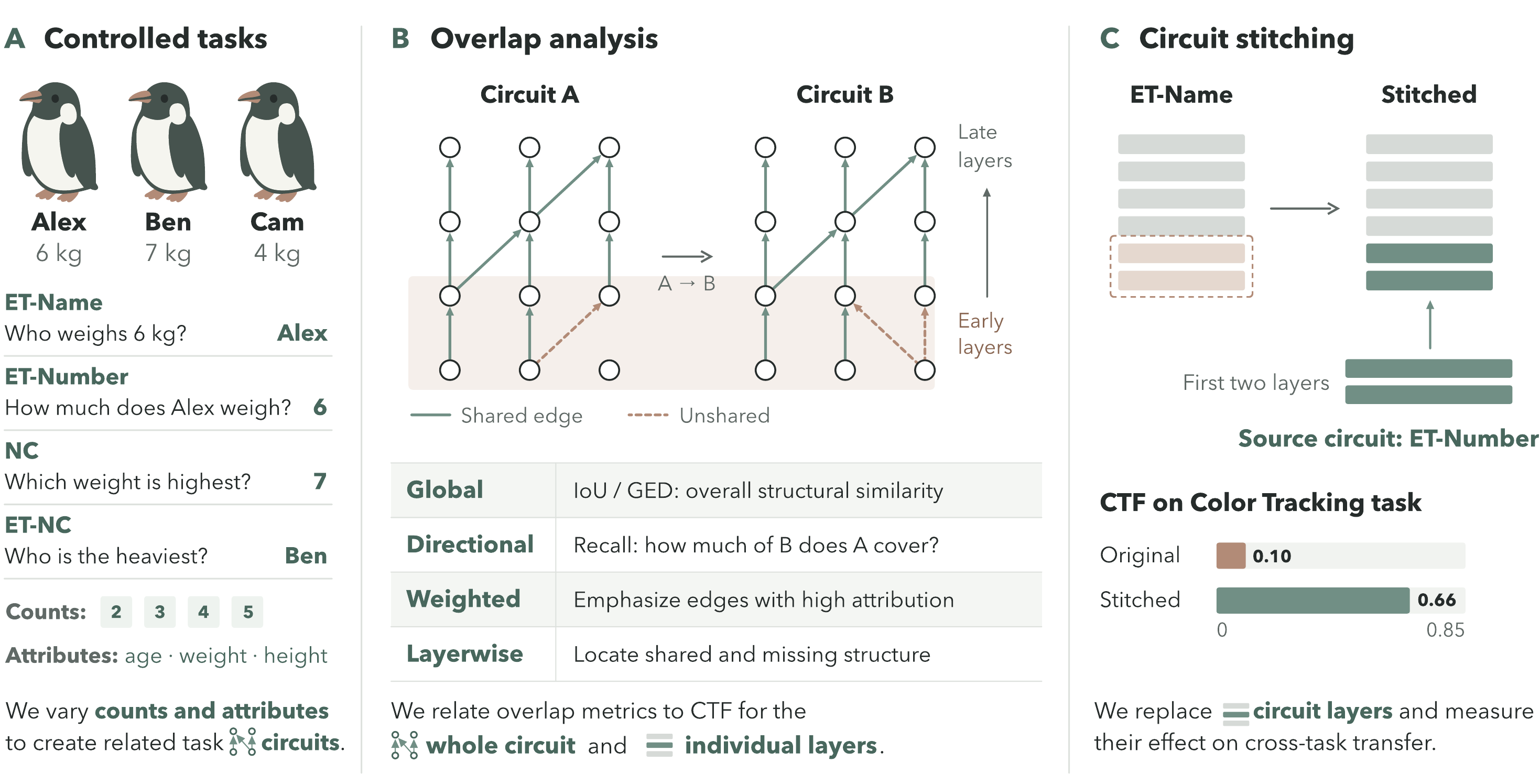}
    \caption{
    \textbf{An overview of our contributions.} (A) We introduce the ``penguins'' task suite, spanning entity tracking (ET) and numerical comparison (NC), with variants controlling entity count (\# of penguins), numerical attributes (age, weight, height), and expected answer return type (a name or a number).
    We extract 144 circuits and analyze 48 to investigate how small task differences affect circuit structure and behavior.
    (B) We analyze unweighted and importance-weighted variants of IoU, recall, and GED.
    At whole-circuit and individual-layer levels, we then relate structural overlap to cross-task faithfulness (CTF).
    (C) We use circuit stitching to test whether localized structural differences causally explain transfer failures that global overlap metrics and CTF obscure.
    E.g., replacing the first two layers of the ET-Name circuit with those from ET-Number raises CTF on color tracking from 0.10 to 0.66, showing the functional importance of early-layer differences.
    }
    \label{fig:penguins_overview}
\end{figure*}

\section{Introduction}

Large language models have been shown to increasingly display complex task solving abilities, and understanding the inner workings of these abilities has become a central challenge of mechanistic interpretability~\citep{saphra2024mechanistic}.
Circuits, minimal causal subgraphs of model components responsible for specific inference-time behaviors, offer a grounded lens for this investigation.
Prior work identified circuits for tasks such as indirect object identification (IOI;~\citet{wang2023interpretability}) and greater-than~\citep{hanna2023how}, revealing that models implement recognizable algorithms in network structures.

Given the success of circuit discovery for individual tasks, a natural follow-up is whether circuits for related tasks share structure.
Current approaches measure Jaccard-based intersection-over-union component overlap (IoU; \citet{merullo2024circuit}) across very different tasks~\citep{hanna2024have,hanna2025formal}.
However, high IoU does not reliably predict a circuit's ability to perform a different task, known as cross-task faithfulness (CTF; \citet{hanna2024have}), suggesting that IoU alone is inadequate (Figure~\ref{fig:penguins_overview}).
Comparisons across disparate tasks further obscure whether this disagreement reflects differences between task families, between tasks within the same family, or between variants of the same task.
Moreover, multiple structurally distinct circuits may faithfully perform a task or variant~\citep{meloux2025everything,chen2026all}, raising a more fundamental question of whether related behaviors reuse common functional modules~\citep{holtzman2025generative,he2025towards}.
Controlled circuit comparisons are therefore necessary to distinguish mechanism reuse across tasks and task variants.
CTF establishes functional transfer, but component overlap is still required to determine whether that transfer reflects reuse of the same mechanism or a structurally distinct solution.

Against this backdrop, we expand the circuit overlap suite to include \emph{weighted} and unweighted variants of IoU, recall, and graph edit distance (GED).
Weighted metrics emphasize shared edges with high importance score from the circuit discovery process.
We also propose a compositional task suite ``penguin tracking'', which spans the entity tracking (ET) and numerical comparison (NC) task families, and four tasks: ET-Name, ET-Number, NC, and the composite ET-NC.
We distinguish variation between task families, between tasks within a family, and between controlled variants of the same task.
We analyze 48 of these circuits with datasets differing based on entity count and the characteristic represented by the number (age), enabling controlled comparison across task families, tasks, and variants.
With a new task and metrics in hand, we address the following questions:
\begin{itemize}
    \item \textbf{RQ1:} Which circuit overlap metrics best correlate with cross-task faithfulness (CTF)?
    \item \textbf{RQ2:} Can circuit components shared across task families be highlighted using overlap metrics and causally validated?
\end{itemize}

We evaluate the six proposed overlap metrics across pairwise comparisons of 52 circuits: 48 penguin circuits and four from prior entity-tracking tasks.
Directed and importance-weighted metrics correlate more with CTF than bidirectional and unweighted counterparts in within-task-variant comparisons.
IoU and GED, meanwhile, are correlationally indistinguishable with regard to CTF (RQ1).
However, these correlations do not extend cleanly to comparisons between tasks, where ET-Name exhibits substantially different CTF from other tasks in the ET family.
This suggests there is more at play than raw global-level overlap, that there is a missing component that is hidden by the other overlap.

Layer-wise analysis explains this task-level exception: ET-Name uses distinct early-layer components associated with lower CTF on other ET tasks.
Shared output types (e.g., numbers vs. names), meanwhile, correspond to late-layer overlap and potentially higher CTF (RQ2).
We causally test these hypotheses using cross-circuit stitching: we place early- or late-layer activations with those from a better-transferring task, or from a task with the target output type.
Both interventions restore CTF, confirming the causal contributions of the identified components.
Overall, localized and importance-aware overlap metrics complement CTF by revealing locations of component reuse and where task mechanisms diverge. 
This framework moves circuit comparison beyond aggregate similarity and functional transfer toward identifying and causally validating similar and reusable components.

\section{Related Work}

\subsection{LLM circuits}
\label{sub:circuits}

A circuit is a sparse computational subgraph of a LLM's neural network that is causally responsible for a behavior~\citep{olah2020zoom,wang2023interpretability}.
Its nodes, such as attention heads and MLPs, consist of edges that represent information flow through the residual stream~\citep{elhage2021mathematical} across layers. 
A circuit can be identified by pairing a clean example of a task with a corrupted example that matches the clean example in all but a few key prompt tokens targeted at changing output behavior \cite{vig2020investigating,meng2022locating,heimersheim2024interpret}.
For example, in a colored-object retrieval task, a corruption could replace the queried color associated with an object (Table~\ref{tab:colors_overview}). 
A circuit's effectiveness to replicate a task for a model is measured through faithfulness.
Given a performance metric M, clean-input model results (M$_{\text{clean}}$), corrupted-input model results (M$_{\text{corrupted}}$), and clean-input circuit results following an ablation of everything outside the circuit to zero, the mean, or corrupted-input activations (M$_{\text{circuit}}$), faithfulness is the proportion of the full model performance recovered by the circuit:
\begin{equation}
\label{eqn:faithfulness}
    \text{Faithfulness} = \frac{M_{\text{circuit}} - M_{\text{corrupted}}}{M_{\text{clean}} - M_{\text{corrupted}}}
\end{equation}

Circuit discovery methods range from causal intervention, marked by activation/path patching~\citep{wang2023interpretability,goldowskydill2023localizing}, to automated edge pruning~\citep{conmy2023towards}, learned component masks~\citep{bhaskar2024finding,davies2023discovering}, and gradient-based approximations~\citep{nanda2023attribution,syed2024attribution}.
Edge Attribution Patching (EAP; \citet{nanda2023attribution,syed2024attribution}) approximates activation patching through a first-order clean-corrupt gradient and picking the top-k edges, a finer unit of measurement than heads~\citep{michel2019sixteen,conmy2023towards}, based on an importance score.
We use EAP with Integrated Gradients (EAP-IG; \citet{hanna2024have}), which similarly approximates signed importance scores for edges denoting their contribution to changing from a clean to a corrupt example, but replaces EAP's first-order backpropagation-gradient with an integrated gradients-path integral~\citep{sundararajan2017axiomatic} as a better approximation~\citep{mueller2025mib} to minimize zero-gradients.
We propose to use these importance scores as weights assigned to each circuit component in order to more precisely measure component overlap between two circuits.

\subsection{Circuit Sharing across Tasks}

Prior work measures circuit overlap using \citet{jaccard1912distribution} similarity, or intersection over union (IoU):
\begin{equation}
\label{eq:iou}
    \text{IoU} = \frac{|A \cap B|}{|A \cup B|} \text{ for circuits } A, B
\end{equation}

where $A$ and $B$ are sets of circuit nodes or edges.
This metric was used to compare colored object entity tracking (ET-Color) and IOI circuits~\citep{merullo2024circuit}, greater-than variants~\citep{hanna2023how}, and IOI examples with different subject and object counts~\citep{nainani2024adaptive}.

However, structural overlap alone does not establish behavioral transfer~\citep{hanna2024have,hanna2025formal}.
Cross-task faithfulness (CTF), a variant of Equation~\ref{eqn:faithfulness}, replaces $M_{\text{circuit}}$ with that of a different circuit on the present task.
\citet{hanna2024have} discover an asymmetry in CTF, where the circuit for task $A$ may perform well on task $B$, but not vice versa.
IoU cannot capture this asymmetry and is sensitive to differences in circuit size and complexity.
The intersection can only be as big as the smaller circuit, while the union is at least as large as the bigger one.
This is especially true in the case of edges, where IoU scores tend to be low even for near-identical tasks with high CTF, such as the comparison of the Country-Capital and Capital-Country circuits by \citet{hanna2024have}.

Directional IoU, or recall, remedies the bidirectionality problem by asking what portion of nodes/edges in one circuit appear in both~\citep{hanna2024have,hanna2025formal}:
\begin{equation}
    \label{eq:recall}
    \text{Recall}(A,B) = \frac{|A \cap B|}{|B|}%
\end{equation}
It tackles the asymmetry problem by creating a one-directional metric that acts similarly to CTF:
A bigger circuit is likelier to have higher CTF and recall when applied to a smaller circuit, but not vice versa.
However, even though recall captures directionality, neither it nor IoU distinguishes important shared components from incidental overlap.
Both metrics can therefore obscure \emph{which components} support cross-task performance.

Existing cross-task circuit studies primarily compare tasks drawn from different datasets and task families~\citep{hanna2024have,hanna2025formal}.
These comparisons cannot isolate circuit differences arising between task families, between tasks, or from uncontrolled data variance.
Other work investigates compositionality in a limited arithmetic environment~\citep{wang2025towards}.
Most similar to us, \citet{mondorf2025circuit} look at compositional tasks for string edits which are similar to each other in dataset setup.
However, these tasks were tested on toy [encoder-decoder] models compiled using Tracr~\citep{lindner2023tracr}.
Our work instead controls variation across task families, tasks, and variants in pretrained decoder models, combining importance-aware and localized overlap with CTF.

\section{Methodology}

Here we introduce the penguins task suite (\ref{sub:penguins_task}),
select a capable transformer (\ref{sub:model_selection}) and circuit discovery method (\ref{sub:eapig}),
define overlap metrics (\ref{sub:overlap_faithfulness_description}),
and introduce layer-wise performance stitching (\ref{sub:layerwise_analysis}).

\subsection{Tasks}
\label{sub:penguins_task}

\begin{table*}
    \centering
    \begin{tabular}{
    l
      >{\raggedleft\arraybackslash}b{9cm}
    }
        \toprule
        Shared Prompt: & \textit{Here is a group of penguins with their name and weight: Ryan weighs 9 kg, Sam weighs 2 kg.}\\
        \midrule
        Task & Example \\
        \midrule
        Entity Tracking-Name (ET-Name) & Who weighs 9kg? Ryan \\
        Entity Tracking-Number (ET-Number) & How much does Ryan weigh? 9 \\
        Numerical Comparison (NC) & Which weight is highest? 9 \\
        Entity Tracking-NC (ET-NC) & What is the name of the heaviest penguin? Ryan \\
        \bottomrule
    \end{tabular}
    \caption{
        Overview of penguins suite across different tasks.
        Importantly, the shared body prompt is the same regardless of the task being performed.
        The shared prompt can however change to incorporate different penguin counts and non-weight characteristics.
    }
    \label{tab:penguins_overview}
\end{table*}

\paragraph{Terminology}
We distinguish across three levels of comparison.
A \emph{task family} groups tasks intending to exercise a common high-level behavior, such as entity tracking (ET) or numerical comparison (NC).
A \emph{task suite} groups tasks based on a common theme, rather than common high level behavior.
A \emph{task} is a controlled input-output mapping in line with the family, such as ET-Name.
A \emph{task variant} establishes the task under a controlled configuration, such as entity count and numerical characteristic.
An \emph{example} is a prompt-answer pair from a variant.

\paragraph{Penguins}
We introduce the penguins task suite, composed of four tasks that vary behavior while preserving prompt format.
We follow \citet{merullo2024circuit} in adapting this dataset from the BIG-Bench~\citep{srivastava2023beyond} `\href{https://github.com/google/BIG-bench/tree/main/bigbench/benchmark_tasks/penguins_in_a_table}{penguins in a table}' task to be fully textual.
We simplify the prompt body to be 2--5 penguins paired with one numerical attribute: age, height, or weight (Table~\ref{tab:penguins_overview}; Figure~\ref{fig:penguins_overview}).

ET-Name and ET-Number are variants of the ``entity tracking'' task family (ET; ~\citet{merullo2024circuit,prakash2024finetuning,oh2026retrieval}) that retrieve a name and numerical attribute, respectively.
Numerical comparison (NC) retrieves the largest/smallest number, while ET-NC combines comparison with name retrieval.
Across all presented cases, the entity tracking tasks are \textbf{named after what is returned} (a number or a name; see Table~\ref{tab:penguins_overview}).
This yields minimally differing tasks for testing whether behavioral composition is reflected in circuit overlap and CTF.

Each clean example is paired with a counterfactual that changes the correct answer while preserving the rest of the prompt.
We consider three corruptions: changing penguin names and numbers (N-corruption), changing the requested return (R), or changing both (NR).
Changing return for ET changes the index of the target entity, while NC switches between largest/smallest number.
Our main experiments utilize R-corruptions to maintain consistency with prior ET studies~\citep{merullo2024circuit,prakash2024finetuning}.
However, we maintain that NR-type captures more of the overall task due to capturing entity formation in addition to selection (see Appendix~\ref{app:nr_corruption}), whereas the R-type only captures the latter.
High-level comparisons of corruptions are reported in Appendix~\ref{app:corruption_circuit_differences}.
Altogether there are 144 established variants across penguin count, characteristics, and corruptions, but we utilize 48 of them due to the restriction to the R-corruption.

\paragraph{Other Tasks}
We test whether observed patterns generalize beyond the penguin task by also evaluating the colored object~\citep{merullo2024circuit} and box tracking~\citep{prakash2024finetuning} ET tasks.
Akin to ET-Name/Number, we split colored objects into ET-Color and ET-Object, and box tracking into ET-Box and ET-Object.
Together these are called the non-penguin entity tracking (NP-ET) tasks.
They will offer some generalization on the ET genre and ensure that uncovered patterns are not just penguin-related.
Additional task details are included Appendix~\ref{app:finer_task_details}.

\subsection{Models}
\label{sub:model_selection}

We benchmarked several small LLMs on the penguins tasks through one-shot greedy decoding:
GPT2 xl~\citep{radford2019gpt2},
LLaMA3.2 1B and 3B~\citep{grattafiori2024llama},
Pythia base and deduped 2.8B~\citep{biderman2023pythia},
and
Qwen3 0.6B and 1.7B~\citep{yang2025qwen3}.
This gave us an idea of how developed models were at various behaviors.
Qwen3-1.7B stood out as the most capable of Penguin-ET+NC, so we went with that model (Full benchmarking results in Appendix~\ref{app:benchmarking}).

\subsection{Finding Circuits}
\label{sub:eapig}

Our circuits are extracted for a one-shot task using EAP-IG on the 0.85 faithfulness threshold set by \citet{hanna2024have,hanna2025formal} that has been used elsewhere~\citep{cheng2026drivesrepresentationsteeringmechanistic}.
We utilized the EAP-IG implementation from~\citet{hanna2024have} which utilizes TransformerLens~\citep{nanda2022transformerlens} as an interface for mechanistically analyzing LLMs.
Faithfulness was calculated using edge counts of 1000, up to 20000~\footnote{out of 317171 total in Qwen3-1.7B}.
This allows for circuits of varying sizes to cope with the varying complexity across tasks.
144 circuits were extracted for all combinations of the penguin suite, and six extracted from the colored and boxed objects tasks.
Circuit sizes are reported in Figures~\ref{fig:circuit_size} and \ref{fig:faithfulness_overall}. 

\subsection{Overlap metrics}
\label{sub:overlap_faithfulness_description}

We now describe the expanded circuit overlap metrics we compute to complement unweighted IoU, recall, and GED.
Prior work utilized only unweighted IoU and recall~\citep{merullo2024circuit,hanna2024have}.
Weighted metric highlight whether circuits share important edges. %
Though we test these on EAP-IG, other circuit finding algorithms utilizing a notion of global importance can also use it.
We measure edge over node overlap because edge-based circuits are more specific~\cite{mueller2025mib}, whereas node overlap can obscure circuit connectivity differences~\citep{hanna2024have,hanna2025formal} due to there being fewer nodes.
We take advantage of the minimum-difference environment by averaging results for all circuits pairs that are the same in all aspects except one we are measuring for (e.g. ET-Name vs ET-Number).
This allows for consistency and fewer variant-related fluctuations.

\paragraph{Weighted Jaccard Similarity/IoU}
\citet{merullo2024circuit} proposed \citet{jaccard1912distribution} similarity, also known as intersection-over-union ~$\left(\frac{|A \cap B|}{|A \cup B|}\right)$ to study cross-task overlap.
Building on this, we construct \textbf{weighted Jaccard similarity} using EAP-IG positive-negative clean-corrupt importance scores , coming to the overall formula:
\begin{equation}
    \label{eq:wiou}
    \frac{\sum \min(|a_i|, |b_i|)}{\sum \max(|a_i|, |b_i|)}
\end{equation}
for $A=\{a_1, \dots, a_x\}, B=\{b_1, \dots, b_x\}$ where $ a_i,b_i $ are the corresponding circuits' importance scores for the $i$th edge.
In effect, weighted IoU becomes the ``smallest importance over largest importance'', rewarding shared important edges.

\paragraph{Weighted Recall}
Recall~$\left(\frac{|A \cap B|}{|B|}\right)$ provides a one-sided measure of how much of circuit B is contained in circuit A.
We develop a \textbf{weighted recall} as follows: 

\begin{equation}
    \label{eq:wrecall}
    \frac{\sum \min(|a_i|, |b_i|)}{\sum |b_i|}
\end{equation}

\paragraph{Graph Edit Distance (GED)}
GED~\citep{sanfeliu1983distance} counts the number of graph edit operations (add, remove, and replacement) needed to get from graph A to B.
Given that edges and nodes are fixed, the edit distance between A and B would be the edge count for edges exclusive to A or B (XOR) $\text{ged}(A,B)$.
To maintain the normalized nature and directionality of previous metrics, we define GED in the following way, equivalent to the S{\o}rensen-Dice coefficient~\citep{dice1945measures,sorensen1948method}:
\begin{equation}
    \text{GED}(A,B)=1-\frac{\text{ged}(A,B)}{\text{ged}(A,\emptyset)+\text{ged}(B,\emptyset)}
\end{equation}

Where ged(A,$\emptyset$) is the count needed to construct a graph from scratch.

\paragraph{Weighted GED}
maintains the GED normalization structure while redefining the raw edit distance in terms of edge weights, with insertion/deletion defined by edge importance and replacement by the difference in importance $\text{wged}(A,B)$:

\begin{equation}
    \text{WGED}(A,B)=1-\frac{\text{wged}(A,B)}{\text{wged}(A,\emptyset)+\text{wged}(B,\emptyset)}
\end{equation}

\subsection{Layerwise Analysis \& circuit stitching}
\label{sub:layerwise_analysis}

We localize similarity by computing each overlap metric layerwise, as determined by the layer of the destination node.
To causally test hypotheses suggested by layerwise overlap, we construct ``stitched'' circuits from a recipient circuit $A$ and donor circuit $B$.
For a set of $n$ early/late layers $L$, we replace edges in $A$ touching $L$ with the corresponding edges from $B$.
We then evaluate the stitched ``skaab'' circuit on the target task using CTF.
For example, to test whether ET-NC combines NC and ET-Name, we can replace the last 4 layers of NC with ET-Name and evaluate the resulting circuit on ET-NC.

\section{Results and Discussion}
\label{sec:results}

First, we will look at the overlap suite with regard to correlating task variants and how movement to the task level can cause correlations to falter (RQ1; \ref{sub:result_global}).
Subsequently, we show how layerwise analysis facilitates fault localization and assess how output format similarity affects both CTF and overlap (RQ2; \ref{sub:layerwise_highlights}).

\subsection{Recall and Weighting correlate best for core-sharing tasks (RQ1)}
\label{sub:result_global}

\begin{table}[H]
    \centering
    \footnotesize
    \setlength{\tabcolsep}{3pt}
    \begin{tabular}{@{}lccc@{}}
        \toprule
        Overlap metric & Count & Attr. & ET \\
        & $n=138$ & $n=92$ & $n=24$  \\
        \midrule
        Jaccard & $0.40\,/\,0.37$ & $0.51\,/\,0.47$ & $-0.07\,/\,0.12$ \\
        W. Jaccard & $0.43\,/\,0.42$ & $0.52\,/\,0.47$ & $-0.13\,/\,-0.11$ \\
        Recall & $0.34\,/\,0.31$ & $\mathbf{0.55}\,/\,0.47$ & $-0.33\,/\,-0.32$ \\
        W. recall & $\mathbf{0.47}\,/\,\mathbf{0.46}$ & $0.52\,/\,\mathbf{0.59}$ & $-0.92\,/\,-0.72$ \\
        GED & $0.40\,/\,0.37$ & $0.52\,/\,0.47$ & $-0.07\,/\,0.12$ \\
        W. GED & $0.43\,/\,0.41$ & $0.54\,/\,0.47$ & $-0.13\,/\,-0.11$ \\
        \bottomrule
    \end{tabular}
    \caption{Pearson $r$ / Spearman $\rho$ correlations with CTF, rounded to two decimals.
    Count and characteristic comparisons hold other task parameters fixed; ET pools ET-Name$\leftrightarrow$ET-Number.
    W. denotes weighted. $n$ is the number of directed circuit-pair comparisons included in each column. Exclusion criterion is detailed in (Appendix~\ref{app:correlation_details}).}
    \label{tab:r_ctf_correlations}
\end{table}

In answering whether circuits with greater structural overlap also transfer more successfully across tasks, we compare our six global overlap metrics with CTF under controlled changes in penguin count and attributes, and between ET-Name and ET-Number (Table~\ref{tab:r_ctf_correlations}).
Across count and attribute variations, all metrics correlate positively with CTF, with Pearson $r$ ranging from $0.34$ to $0.55$.
Weighted recall achieves the highest correlation in three of the four comparisons.
In contrast, pooling ET-Name$\leftrightarrow$ET-Number transfers yields low/negative correlations for all metrics, especially for weighted recall ($r=-0.92$, $\rho=-0.72$).
This suggests a disconnect when comparing across tasks that does not exist within task variants.

\paragraph{Discussion.}
The count and characteristic correlations demonstrate a strong connection between overlap and CTF when dealing with task variants.
This yields a predictable relationship, where increasing entity count increases edge ``scaffolding'' to accommodate additional entities~\citep{nainani2024adaptive}, rather than change anything core.
This lack of core change increases faithfulness to variants with fewer entities.
Yet, there remains a struggle in performance transfer across tasks under the same family, consistent with prior findings that structural overlap does not always reliably predict functional transfer~\citep{hanna2024have}.
Some circuit differences may accommodate changes in the input without substantially affecting functional transfer.
On the other hand, circuits that share many edges may still lack a few components needed for the target task, and this overlap is hidden at a ``global'' overlap level, even with weighted metrics.
The negative ET correlation arises when the two transfer directions are combined: ET-Name covers more of ET-Number's circuit but transfers less successfully than the reverse.
This mismatch motivates examining where shared and missing components occur through layer-wise analysis. 

\subsection{Layer-wise overlap highlights cross-task commonalities and deficiences (RQ2)}
\label{sub:layerwise_highlights}

\begin{figure*}[!t]
    \centering
    \includegraphics[width=0.95\textwidth]{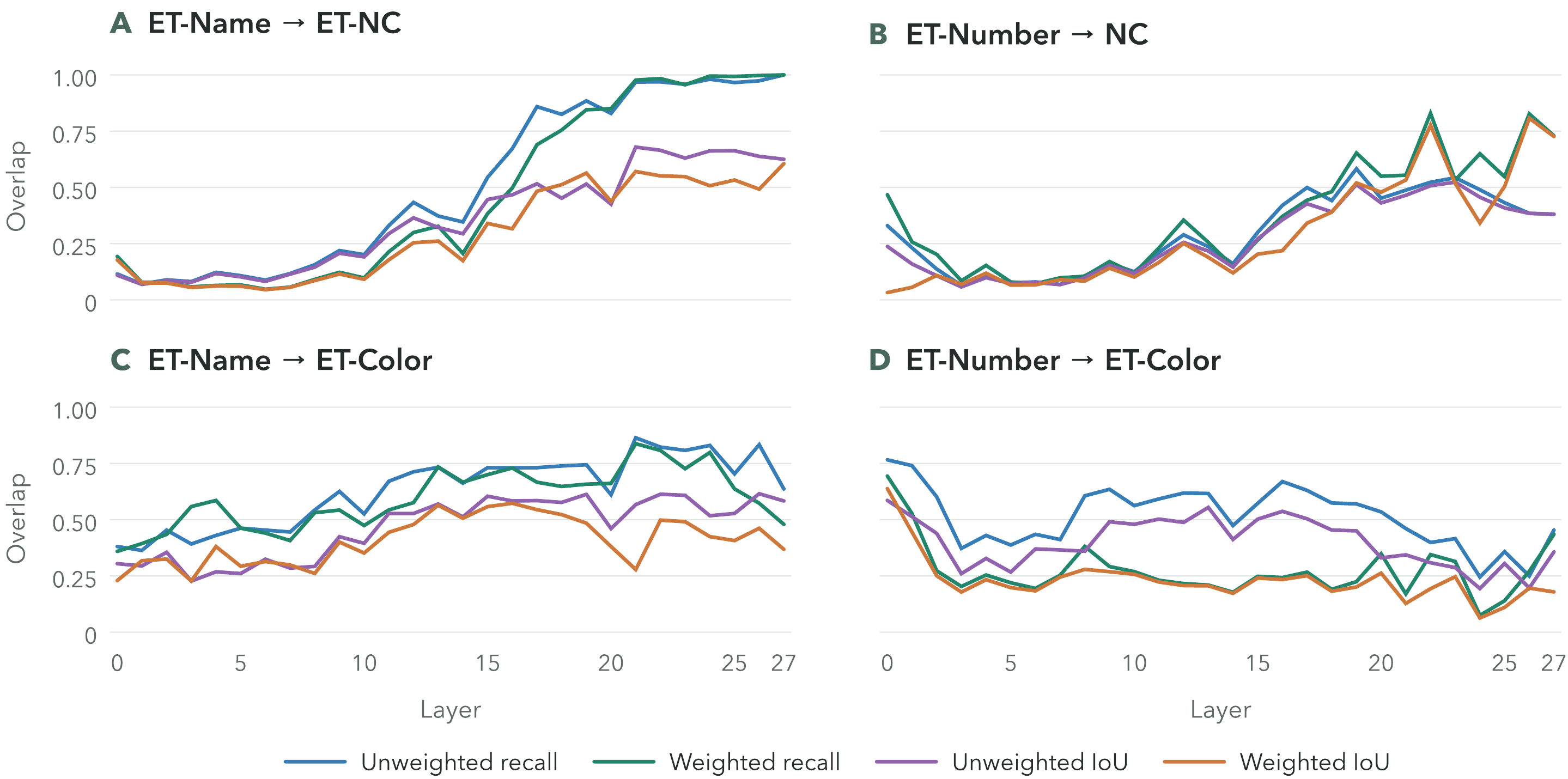}
    \caption{
    Layerwise circuit overlap for four task pairs in Qwen3-1.7B, comparing weighted and unweighted recall and IoU.
    Penguin circuits in the figure use three entities, the age attribute, and R-corruption. ET-Color denotes color tracking.
    Edges are grouped by their source-node layer.
    ET-Name and ET-NC are shown to have major overlap in the final layers, where the same name output is being formed (\ref{fig:layerwise_plots}A).
    Similarly, the ET-Number and NC circuits have higher overlap in later layers as a result of both forming and promoting numeric output (\ref{fig:layerwise_plots}B).
    The bottom row gives a layer-wise overview of the ET-Name and Number divergence in overlap and comparison.
    ET-Name generally has more overlap than ET-Number with ET-Color (as well as other ET tasks, see 
Appendix~\ref{app:r_comparisons}), with the exception of the first two layers where ET-Number shares more components (\ref{fig:layerwise_plots}CD).
    }
    \label{fig:layerwise_plots}
\end{figure*}

\begin{table*}[!t]
	\centering
	\begin{tabular}{@{}llllrr@{}}
		\toprule
		Circuit & Stitch-Circuit & Stitch Layers & Edge Size                 & Task     & CTF                     \\ \midrule
		ET-NC   & ET-Number      & Last 4        & $11846 \rightarrow 11832$ & NC       & $0.67 \rightarrow 0.74$ \\
		NC      & ET-Name        & Last 4        & $12708 \rightarrow 12555$ & ET-NC    & $0.40 \rightarrow 0.56$ \\
		ET-Name & ET-Number      & First 2       & $4477 \rightarrow 4618$   & Box-BT   & $0.21 \rightarrow 0.31$ \\
		        &                &               &                           & Box-OT   & $0.14 \rightarrow 0.77$ \\
		        &                &               &                           & Color-CT & $0.10 \rightarrow 0.66$ \\
		        &                &               &                           & Color-OT & $0.14 \rightarrow 0.63$ \\ \bottomrule
	\end{tabular}
	\caption{
		Cross-Task Faithfulness (CTF) comparison results when the first/last n layers of a circuit are replaced with those of a stitch circuit.
		Given that there is late-layer similarity in output format, ET-NC+ET-Number perform better on NC, as do NC+ET-Name on ET-NC.
		Similarly, given the overlap in important components between ET-Number and non-penguin ET, stitching the first two layers of ET-Number onto ET-Name boosts CTF.
		The exception is on Box-BT, which we suspect holds the ``multiple choice'' circuit that is required for outputting a single letter.
		All of this is done with minimal edges added using circuits with a baseline of 0.85 faithfulness.
        The first two rows are made by averaging 12 pairwise comparisons, while rows 2--4 are made using the average of three each.
	}
	\label{tab:stitch_results}
\end{table*}

Here we will look at a layer-by-layer analysis of various cross-task comparisons.
We will bring up correlations that appear in Figure~\ref{fig:layerwise_plots} and back up claims causally using the stitching in Table~\ref{tab:stitch_results}.
Concretely, we will analyze the tendency of ET-Name to fail on other ET tasks, as well as the overlap gain associated with same-output tasks.

\paragraph{Early-Layer overlap is required for cross-task CTF}
ET-Name globally contains more of other ET circuits than does ET-Number, but has near-zero CTF compared to ET-Number's 0.4--0.57 (Table~\ref{tab:r_summary_overlaps_overall} for fuller comparison).
Layerwise analysis points to the first two layers (Figure~\ref{fig:layerwise_plots}CD) because ET-Name otherwise matches or exceeds ET-Number's overlap with ET-Color (a finding consistent across non-penguin tasks, see Table~\ref{tab:stitch_results}).
This suggests that ET-Name's mechanisms in the first two layers are unique to it, and stitching provides causal confirmation.
Replacing the first two rows of ET-Name with ET-Number improves CTF on non-penguin ET from $0.1 \rightarrow [0.63,0.73]$ on three of four comparisons (Table~\ref{tab:stitch_results} rows 3--6).
These gains require only a 3.15\% increase in circuit size, causally implicating the early layers as the reason for performance degradation rather than size alone.

\paragraph{Output similarity raises late-layer overlap}

Global overlap is influenced by similarity in output format (ET-NC$\rightarrow$ET-Name, NC$\rightarrow$ET-Number), but this similarity does not consistently predict higher CTF (Table~\ref{tab:r_summary_overlaps_overall}).
Layerwise analysis localizes shared-output overlap to the final layers (Figure~\ref{fig:layerwise_plots}AB), where logit lens shows increased promotion of answer tokens (Figure~\ref{fig:logitlens_qwen17}; \citet{nostalgebraist2020interpreting,geva2022transformer}).
This suggests that a bulk of the overlap comes from wrangling the particular output at the end of a task, rather than something more ``core'' to the task, such as whether entity tracking or numerical comparison is being performed.
Replacing the final four layers of ET-NC with those of ET-Number increases CTF from 0.67 to 0.74, relative to the target-circuit faithfulness of 0.85.
Replacing NC's final layers with those of ET-Name similarly increases CTF on ET-NC from 0.40 to 0.56 (Table~\ref{tab:stitch_results} rows 1--2).
These gains occur despite decreasing circuit size, causally implicating output-aligned late-layer components in output formation of cross-task transfer.

\paragraph{Discussion}
Together, these results show how global overlap and CTF can disagree.
This can be done through concealing small, but important, sets of components, as in ET-Name, while shared output increases late layer overlap and only increases CTF if the task family is similar.
The stitching results support both interpretations with negligible edge count increase: early layer replacement restores faithfulness transfer from ET-Name to other members of ET, whereas late-layer replacements improves transfer across tasks with different output types.
This contrasts with previous cases where improved cross-task performance accompanies substantially larger circuits, such as the hypernymy circuit of \citet{hanna2025formal} and prepend circuit of \citet{mondorf2025circuit}.
Smaller recovery on Box-BT may reflect the necessity of an additional multiple-choice output mechanism (Appendix~\ref{sub:box_mcqa}), while NC's incomplete transfer to ET-NC may reflect lack of a need to create entities from names in the first place (Figure~\ref{fig:penguin_logit_diff}).
These findings demonstrate why localized, importance-aware overlap overlap and causal validation are needed alongside CTF to distinguish reusable components from task-specific structure.

\section{Conclusion}

In this work we propose importance-weighted metrics for transformer circuit component overlap and evaluate them using our penguins suite of tasks.
Recall and importance-weighted metrics align best with CTF under task variants, but ET-Name demonstrates difficulty in using global overlap to attempt correlations for within-task-family performance.
Layerwise comparisons localize this discrepancy to task-specific early- and late-layer components, and cross-circuit stitching causally confirms layer importance on CTF.

These findings clarify what circuit overlap establishes about component sharing and modularity.
Global overlap establishes overall structure sharing, whereas importance awareness and localization identifies component reuse across behaviors.
When combined with causal validation, this provides a stronger basis for determining whether related tasks rely on common functional modules rather than diverging circuits replicating a behavior.

\section*{Limitations}

We analyzed the penguins task suite, which included entity tracking and numerical comparison tasks.
We also compared the entity tracking tasks to other entity tracking tasks, but did not extend beyond them.
Future work should compare a wider variety of tasks, such as greater-than~\citep{hanna2023how} and multiple-choice~\citep{wiegreffe2025answer} which hold comparison to numerical comparison and Box-BT, as well as more dissimilar tasks like capital-country and subject-verb agreement.
Additionally, similar analyses should be performed on other small open-weight models that perform well on the ET-NC task.
We have demonstrated that similar decoding patterns exists within Qwen3-0.6B, and that decoding is more concentrated within Llama3.2-3B (Appendix~\ref{app:other_models}).
However, more models within and across families should be studied with a compositionality-focused circuit analysis.

There are also potential issues with circuit uniqueness/stability.
Several papers have taken issue with EAP~\citep{nanda2023fact,syed2024attribution} due to its instability~\citep{meloux2025everything,makou2026many,chen2026all}, though current evidence extending this instability to EAP-IG is circumstantial at best (\citet{makou2026many} finding instability for the string copying circuit).
Others posit the existence of multiple low-overlap circuits explaining the same task and dataset, especially if the task is simple and the model big~\citep{meloux2025everything,chen2026all}.
Variance can go under a ``task variant'' to simply resampling a dataset for a task variant~\citep{meloux2025mechanistic}.
We attempt to correct for this by aggregating several pairwise comparisons at the task variant level and having weighted metrics highlight key components, though future work should still attempt within-variant resampling as a stability check.

Additionally, circuit-architectural constraints prevented us from creating outputs that spanned multiple tokens.
This is crucial for numerical output, where many tokenizers, such as that of Qwen3 and LLaMA 1 and 2, separate numbers into individual digits, hereby limiting tasks to single-digit numbers.
One workaround has been to use a multiple-choice format~\citep{wiegreffe2025answer,lieberum2023circuit}, but such a workaround sacrifices a task's ecological validity~\citep[515-516]{bronfenbrenner1977toward} due to rigidly forcing the model to solve the multiple-choice problem rather than generating a direct answer~\citep{balepur2025which}.
Very recent work has proposed circuit-tracing algorithms for multi-token generation \cite{cheng2026drivesrepresentationsteeringmechanistic,sankaranarayanan2026activationsteeringgenerativecausal}.
Future work should work to address this inability to work with multi-token prediction in a more direct way without sacrificing prompt structure.

Moreover, circuit stitching is great for causally confirming the importance of circuit component importance for a task.
However, the stitching explored in this work focuses on layer-wise transfer, which is more coarse than the fine-grained circuit abstraction of dealing in terms of nodes and edges.
Layers make for ``a natural mediator for exploratory interventions''~\citep{mueller2024quest}, but future stitching attempts should more cohesively integrate with the fine-grained nature of circuits.

\bibliography{sources}

\appendix

\section{Task Description}
\label{app:finer_task_details}

This section gives a finer overview of the different tasks employed.
For the penguins task, we primarily provide examples of corruptions across different tasks.
For non-penguin tasks, we give examples of each.

\subsection{Penguin corruptions}
\label{app:penguin_corruptions}

The penguins task (Subsection~\ref{sub:penguins_task}) operates under three separate corruptions:
Name/number corruption (N), return corruption (R), and a corruption that performs both (NR).
With N-corruptions, we ensured that the index/return type was consistent.
For example, with ET-Number:

\begin{quote}
    Clean: Here is a group of penguins with their name and weight: Anna weighs 4 kg, Kyle weighs 9 kg. What weight is Anna?
    
    Corrupt: Here is a group of penguins with their name and weight: Ed weighs 2 kg, Carl weighs 6 kg. What weight is Ed?
\end{quote}

Note that the index of the requested penguin is the same, just the names/numbers are different.
Both the clean and corrupt variant request the very first penguin that appears in the example.
Then, the N-corruption for NC variants would have the question remain the same ``Which weight is lowest?''

For R-style corruptions, the main text remains the same, but the question asked is corrupted.
For ET variants this picks a different index, while for NC the question switches between highest/lowest weight:

\begin{quote}
    Text: Here is a group of penguins with their name and weight: Anna weighs 4 kg, Kyle weighs 9 kg.

    ET-Number clean: What weight is Anna?
    
    ET-Number corrupt: What weight is Kyle?
    
    NC clean: Which weight is lowest?
    
    NC corrupt: Which weight is highest?
\end{quote}

For NR-style corruptions, both N and R corruptions take place, switching both names/numbers and index/extrema:

\begin{quote}
    ET-Number Clean: Here is a group of penguins with their name and weight: Anna weighs 4 kg, Kyle weighs 9 kg. What weight is Anna?
    
    ET-Number Corrupt: Here is a group of penguins with their name and weight: Ed weighs 2 kg, Carl weighs 6 kg. What weight is Carl?
    
    NC Clean: Here is a group of penguins with their name and weight: Anna weighs 4 kg, Kyle weighs 9 kg. Which weight is lowest?
    
    NC Corrupt: Here is a group of penguins with their name and weight: Ed weighs 2 kg, Carl weighs 6 kg. Which weight is highest?
\end{quote}

These corruptions result in very different circuits of varying sizes, with N-corruptions creating the smallest circuits while NR is somewhat larger than R (Figure~\ref{fig:circuit_size}).
This corresponds with past literature urging to think about what mechanisms different corruptions highlight, as different corruptions capture and miss different mechanisms~\citep{heimersheim2024interpret}.
For example, performing an R-corruption causes NC to be similar to ET-NC.
This is because the primary mechanism captured is the one performing the numerical comparison.
Generally, in order to maximize circuit encompassment, the within-Penguin analysis is performed on NR-corrupted circuits.
This captures entity creation as well as output task differences.

\subsection{Non-Penguin variations}

\begin{table*}
    \centering
    \begin{tabular}{
    l
    r
      >{\raggedleft\arraybackslash}b{7cm}
    }
        \toprule
         & Query: & \textit{Body: Q: On the floor, I see an orange notebook, a blue pencil, and a green bowl.} \\
        Subtask & & Example \\
        \midrule
        Entity Tracking-Color (ET-Color) & Clean: & What color is the notebook? \textbf{Orange}\\
        & Corrupt: & What color is the pencil? \textbf{Blue}\\
        Entity Tracking-Object (ET-Object) & Clean: & What object is orange? \textbf{Notebook}\\
        & Corrupt: & What object is blue? \textbf{Pencil}\\
        \bottomrule
    \end{tabular}
    \caption{
        Overview of colored objects and corruptions across different subtasks. Bold indicates the correct response that the model should produce.
    }
    \label{tab:colors_overview}
\end{table*}

\begin{table*}
    \centering
    \begin{tabular}{
    l
    r
      >{\raggedleft\arraybackslash}b{6cm}
    }
        \toprule
        & Query: & \textit{The orange is in Box V, the mirror is in Box X, and the hammer is in Box R.} \\
        Subtask & & Example \\
        \midrule
        Entity Tracking-Box (ET-Box) & Clean: & The orange is in Box \textbf{V}\\
        & Corrupt: & The mirror is in box \textbf{X}\\
        Entity Tracking-Object (ET-Object) & Clean & Box V contains the \textbf{orange}\\
        & Corrupt: & Box X contains the \textbf{mirror}\\
        \bottomrule
    \end{tabular}
    \caption{
        Overview of boxed objects and corruptions across different subtasks. Bold indicates the correct response that the model should produce.
    }
    \label{tab:box_overview}
\end{table*}

For generalization, we looked at other established ET tasks to compare to penguins, colored and boxed objects.
Both of these tasks contain three entities and corrupt only which entity is asked about.
Each task also has variations depending on the return type.
These are outlined in Table~\ref{tab:colors_overview}.
Similarly, the boxed objects task has ET-Box, ET-Object, and ET-Both, an example of which is in Table~\ref{tab:box_overview}.

\section{Model Benchmarking}
\label{app:benchmarking}

\begin{table*}[hbt!]
    \centering
    \begin{adjustbox}{max width=\textwidth}
    \begin{tabular}{lrrrrrrrrrrrr}
        \toprule
        & \multicolumn{12}{c}{\bfseries Accuracy}\\
        \cmidrule(lr){2-13}
         & \multicolumn{3}{l}{$n_{\text{penguins}}=2$} & \multicolumn{3}{c}{3} & \multicolumn{3}{c}{4} & \multicolumn{3}{c}{5} \\
         \cmidrule(lr){2-4}\cmidrule(lr){5-7}\cmidrule(lr){8-10}\cmidrule(lr){11-13}
         & ET & NC & Both & ET & NC & Both & ET & NC & Both & ET & NC & Both \\
        \midrule
gpt2-xl & 0.58 & 0.49 & 0.47 & 0.40 & 0.30 & 0.30 & 0.33 & 0.21 & 0.24 & 0.27 & 0.20 & 0.18 \\
Pythia-2.8b & \bfseries 0.76 & 0.50 & 0.47 & 0.64 & 0.29 & 0.33 & 0.52 & 0.21 & 0.25 & 0.47 & 0.20 & 0.20 \\
Pythia-2.8b-d & \bfseries 0.75 & 0.53 & 0.47 & 0.65 & 0.32 & 0.34 & 0.55 & 0.23 & 0.26 & 0.48 & 0.23 & 0.20 \\
Llama3.2-1B & 0.55 & \bfseries 0.74 & 0.54 & 0.59 & 0.60 & 0.35 & 0.56 & 0.49 & 0.27 & 0.54 & 0.46 & 0.21 \\
Llama3.2-1B-it & \bfseries 0.90 & \bfseries 0.74 & 0.55 & \bfseries 0.90 & 0.64 & 0.40 & \bfseries 0.89 & 0.63 & 0.31 & \bfseries 0.86 & 0.60 & 0.27 \\
Llama3.2-3B & \bfseries 0.95 & \bfseries 0.91 & 0.66 & \bfseries 0.97 & \bfseries 0.84 & 0.61 & \bfseries 0.96 & \bfseries 0.79 & 0.58 & \bfseries 0.95 & \bfseries 0.77 & 0.54 \\
Llama3.2-3B-it & \bfseries 0.94 & \bfseries 0.93 & \bfseries 0.81 & \bfseries 0.95 & \bfseries 0.86 & \bfseries 0.80 & \bfseries 0.95 & \bfseries 0.82 & \bfseries 0.80 & \bfseries 0.94 & \bfseries 0.79 & \bfseries 0.82 \\
Qwen3-0.6B-b & \bfseries 0.96 & \bfseries 0.95 & 0.62 & \bfseries 0.94 & \bfseries 0.91 & 0.46 & \bfseries 0.91 & \bfseries 0.88 & 0.39 & \bfseries 0.90 & \bfseries 0.85 & 0.33 \\
Qwen3-0.6B & \bfseries 0.92 & \bfseries 0.94 & 0.56 & \bfseries 0.93 & \bfseries 0.88 & 0.38 & \bfseries 0.88 & \bfseries 0.84 & 0.34 & \bfseries 0.88 & \bfseries 0.82 & 0.26 \\
Qwen3-1.7B-b & \bfseries 0.97 & \bfseries 0.94 & {\cellcolor{gray!60}} \bfseries 0.96 & \bfseries 0.98 & {\cellcolor{gray!60}} \bfseries 0.91 & {\cellcolor{gray!60}} \bfseries 0.94 & \bfseries 0.97 & {\cellcolor{gray!60}} \bfseries 0.90 & {\cellcolor{gray!60}} \bfseries 0.93 & \bfseries 0.97 & {\cellcolor{gray!60}} \bfseries 0.89 & {\cellcolor{gray!60}} \bfseries 0.92 \\
Qwen3-1.7B & {\cellcolor{gray!60}} \bfseries 0.98 & {\cellcolor{gray!60}} \bfseries 0.96 & \bfseries 0.82 & {\cellcolor{gray!60}} \bfseries 0.98 & \bfseries 0.90 & \bfseries 0.86 & {\cellcolor{gray!60}} \bfseries 0.98 & \bfseries 0.88 & \bfseries 0.86 & {\cellcolor{gray!60}} \bfseries 0.97 & \bfseries 0.87 & \bfseries 0.88 \\
        \bottomrule
    \end{tabular}
    \end{adjustbox}
    \caption{Accuracy for small LLMs across penguin tasks, with accuracy above 0.6 is bolded, while maximum values are highlighted in gray. All was conducted within a one-shot context.
    Entity Tracking is the mean of both ET-Name and ET-Number.
    The results for individual ET sub-categories are in Table~\ref{tab:benchmarking_et_variants}.
    Pythia-d denotes the deduplicated Pythia variant.
    Qwen3-b is ``base'' non-instruction-tuned
    }
    \label{tab:benchmarking_small_models}
\end{table*}

\begin{table*}[hbt!]
    \centering
\begin{tabular}{lrrrrrrrr}
        \toprule
        & \multicolumn{8}{c}{\bfseries Entity Tracking Accuracy}\\
        \cmidrule(lr){2-9}
 & \multicolumn{2}{r}{$n_{\text{penguins}}=2$} & \multicolumn{2}{r}{3} & \multicolumn{2}{r}{4} & \multicolumn{2}{r}{5} \\
         \cmidrule(lr){2-3}\cmidrule(lr){4-5}\cmidrule(lr){6-7}\cmidrule(lr){8-9}
 & Name & Num & Name & Num & Name & Num & Name & Num \\
        \midrule
gpt2-xl & 0.49 & 0.67 & 0.35 & 0.46 & 0.31 & 0.36 & 0.25 & 0.29 \\
Pythia-2.8b & \bfseries 0.81 & \bfseries 0.71 & 0.67 & 0.61 & 0.57 & 0.47 & 0.48 & 0.46 \\
Pythia-2.8b-d & \bfseries 0.78 & \bfseries 0.73 & 0.65 & 0.66 & 0.56 & 0.54 & 0.46 & 0.51 \\
Llama3.2-1B & 0.65 & 0.44 & 0.50 & 0.69 & 0.44 & 0.69 & 0.37 & \bfseries 0.72 \\
Llama3.2-1B-it & \bfseries 0.85 & \bfseries 0.95 & \bfseries 0.87 & \bfseries 0.92 & \bfseries 0.87 & \bfseries 0.91 & \bfseries 0.86 & \bfseries 0.87 \\
Llama3.2-3B & \bfseries 0.97 & \bfseries 0.94 & \bfseries 0.98 & \bfseries 0.96 & \bfseries 0.98 & \bfseries 0.95 & \bfseries 0.96 & \bfseries 0.94 \\
Llama3.2-3B-it & \bfseries 0.98 & \bfseries 0.91 & \bfseries 0.98 & \bfseries 0.93 & \bfseries 0.98 & \bfseries 0.92 & \bfseries 0.97 & \bfseries 0.91 \\
Qwen3-0.6B-b & \bfseries 0.96 & {\cellcolor{gray!60}} \bfseries 0.96 & \bfseries 0.91 & {\cellcolor{gray!60}} \bfseries 0.97 & \bfseries 0.86 & \bfseries 0.95 & \bfseries 0.85 & {\cellcolor{gray!60}} \bfseries 0.95 \\
Qwen3-0.6B & \bfseries 0.92 & \bfseries 0.93 & \bfseries 0.94 & \bfseries 0.93 & \bfseries 0.90 & \bfseries 0.87 & \bfseries 0.86 & \bfseries 0.90 \\
Qwen3-1.7B-b & {\cellcolor{gray!60}} \bfseries 1.00 & \bfseries 0.94 & {\cellcolor{gray!60}} \bfseries 1.00 & \bfseries 0.95 & {\cellcolor{gray!60}} \bfseries 1.00 & \bfseries 0.94 & \bfseries 1.00 & \bfseries 0.94 \\
Qwen3-1.7B & \bfseries 1.00 & \bfseries 0.96 & \bfseries 1.00 & \bfseries 0.96 & \bfseries 1.00 & {\cellcolor{gray!60}} \bfseries 0.95 & {\cellcolor{gray!60}} \bfseries 1.00 & \bfseries 0.95 \\
        \bottomrule
    \end{tabular}
    \caption{Entity Tracking Accuracy for small LLMs across penguin tasks, with accuracy above 0.6 is bolded, while maximum values are highlighted in gray. All was conducted within a one-shot context.
    Pythia-d denotes the deduplicated Pythia variant.
    }
    \label{tab:benchmarking_et_variants}
\end{table*}

For benchmarking we tested out several models with $<3\text{B}$ parameters.
Predominantly, only Qwen3-1.7B (base and tuned; \citet{yang2025qwen3}) and Llama 3.2-3B-it~\citep{grattafiori2024llama} were able to perform ET-NC at $>80\%$ (``Both'' under Table~\ref{tab:benchmarking_small_models}).
However, the tests on base Qwen and Llama-it were conducted posthoc, so we initially went with Qwen3-1.7B default (which is tuned) as the only model reliably performing ET-NC.
ET-Name and ET-Number were combined in Table~\ref{tab:benchmarking_small_models} under ET to save on column space.
We separately include a table looking at ET-Name and ET-Number individually (Table~\ref{tab:benchmarking_et_variants}).
For the best-performing models, results were close, though ET-Number was consistently a somewhat more difficult task.

The inclusion of base and tuned versions of models gives an opportunity to analyze how fine-tuning affects circuit formation~\citep{prakash2024finetuning}, particularly for ET-NC.
In the case of Qwen, it would be analyzing a generic case of edge sharpening.
The case of Llama will offer an interesting case where the base model is weaker, entering discussions with prior work regarding this case~\citep{wang2025towards}.

\section{Behavioral Analysis for Qwen3-1.7B}
\label{app:behavior_qwen17}

\begin{figure*}
    \centering
    \includegraphics[width=\textwidth]{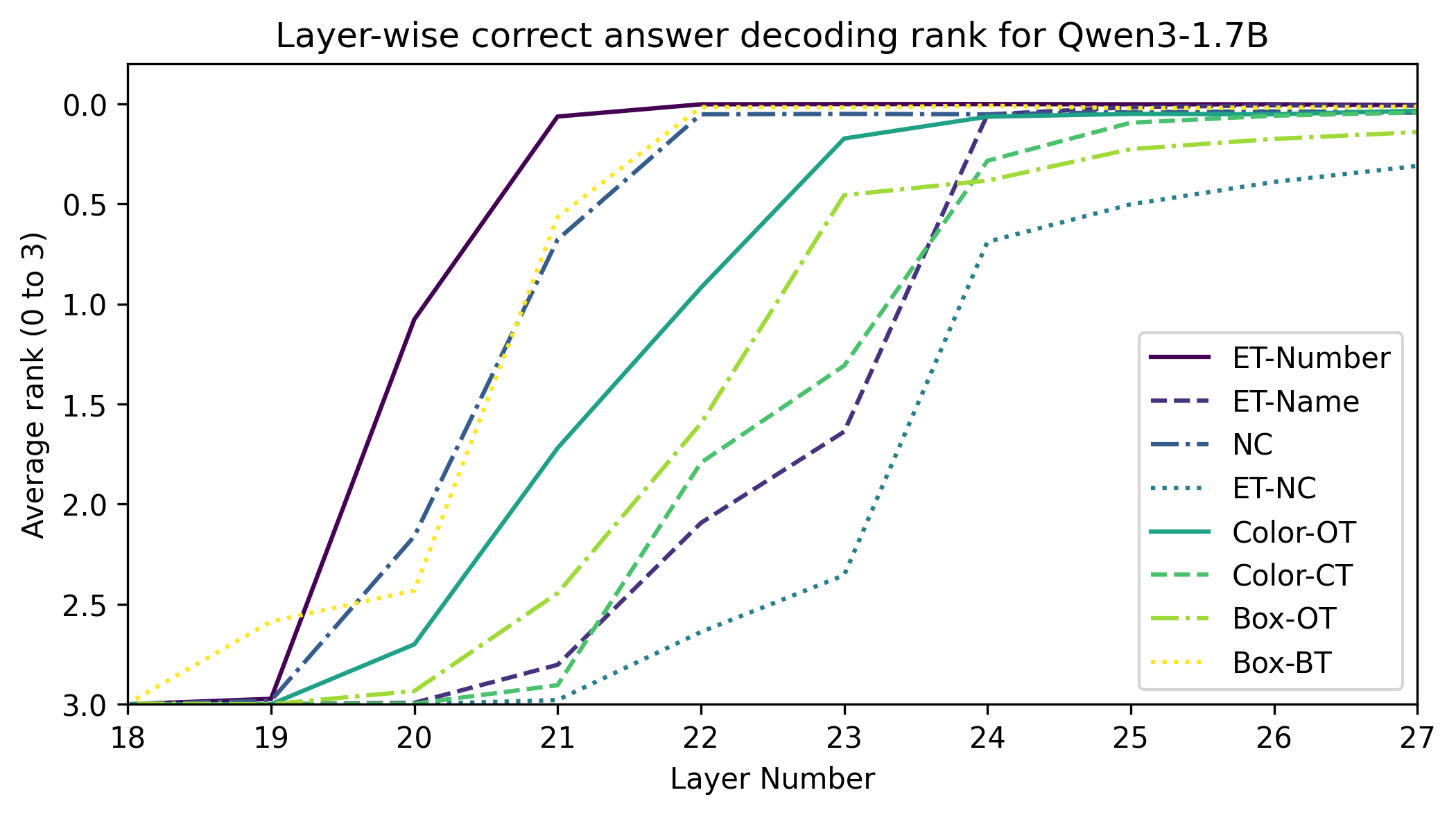}
    \caption{
    A logit lens~\citep{nostalgebraist2020interpreting} per-layer top-3 decoding overview of penguin and non-penguin entity tracking tasks, as well as two numerical comparison tasks.
    The top answer will be index 0, and answers not appearing in the top three results receive a rank of 3.
    Tasks with digit (ET-Number and NC) and letter-oriented (ET-Box from Table~\ref{tab:box_overview}) output receive ``first-class treatment'' and are decoded first.
    Both non-penguin object tracking tasks are decoded a couple layers later.
    Name-oriented outputs (ET-Name and ET-NC) and color tracking (ET-Color from Table~\ref{tab:colors_overview}) occur later over a longer period
    }
    \label{fig:logitlens_qwen17}
\end{figure*}

\begin{figure*}
    \centering
    \includegraphics[trim={40cm 1cm 0 1cm},clip,width=0.45\textwidth]{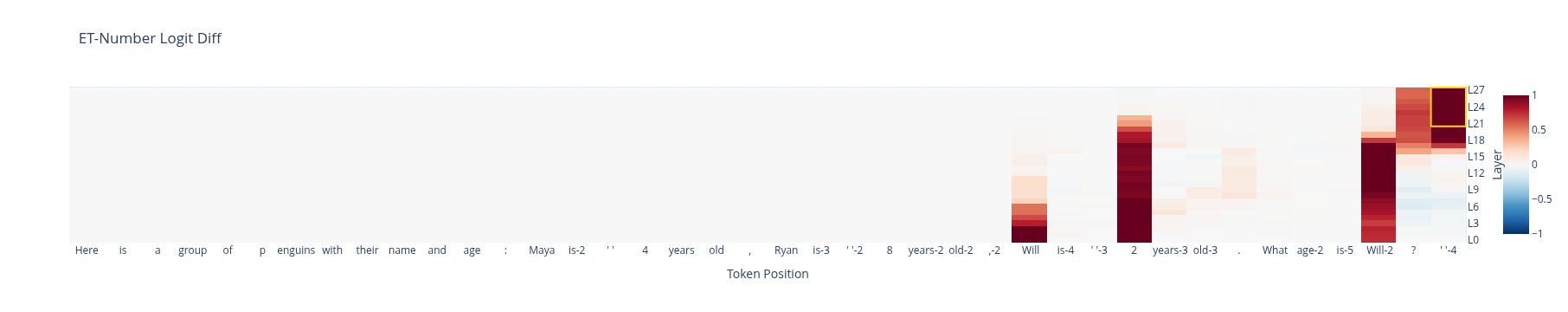}
    \includegraphics[trim={40cm 1cm 0 1cm},clip,width=0.45\textwidth]{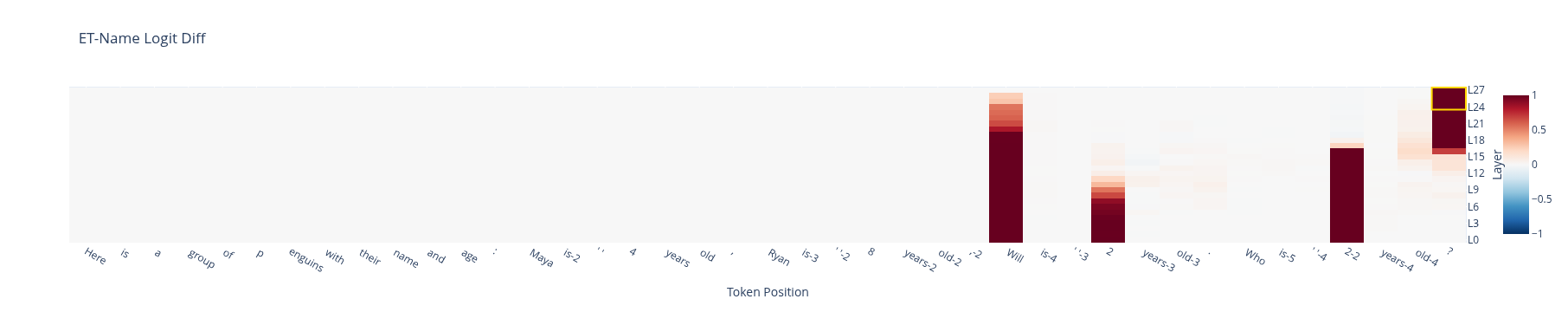}
    \includegraphics[trim={40cm 1cm 0 1cm},clip,width=0.45\textwidth]{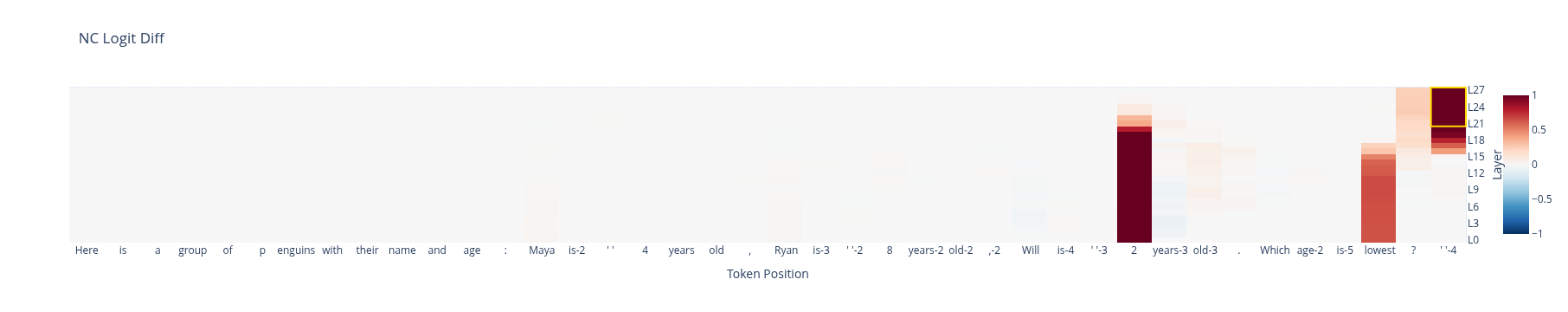}
    \includegraphics[trim={40cm 1cm 0 1cm},clip,width=0.45\textwidth]{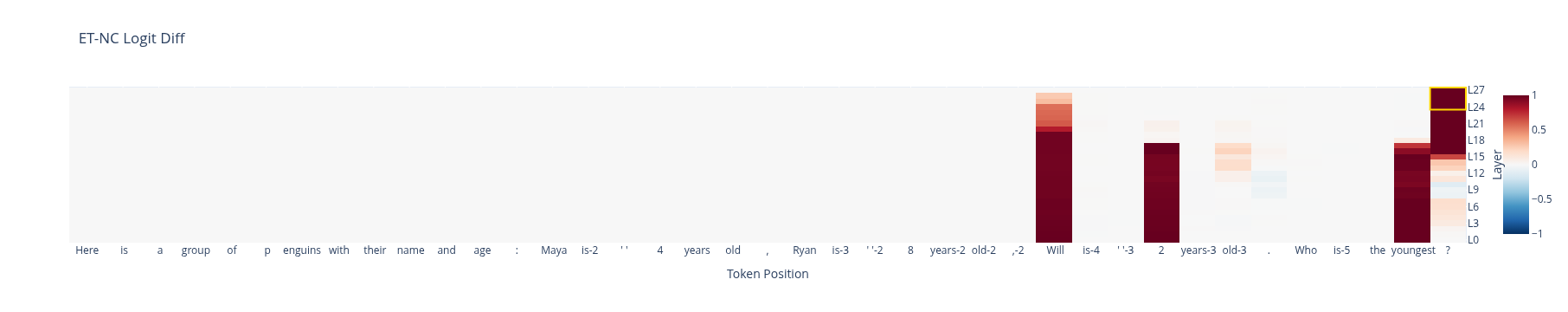}
    \caption{
    Logit difference graphs for Qwen3-1.7B across our four penguin tasks:
    Entity Tracking-Number (ET-Number; top-left, return number associated with a penguin),
    Entity Tracking-Name (ET-Name; top-right, return name associated with a number),
    Numerical Comparison (NC; bottom-left, return largest/smallest number),
    and
    Entity Tracking-Numerical Comparison (ET-NC; bottom-right, return name associated with largest/smallest penguin).
    Each image is a combination of several corruptions meant to expose different parts of the circuit.
    Golden borders indicate the layers where the output token is the top decoded answer.
    There is a common pattern for most of these tasks of early-mid-layer processing followed by late-layer pulling.
    The layer the answer first appears in depends on if the output is a digit or name.
    This is consistent across other similar tasks, indicating a smooth transition between mechanisms depending on the output type.
    }
    \label{fig:penguin_logit_diff}
\end{figure*}

We conducted a behavioral analysis using logit lens~\citep{nostalgebraist2020interpreting} and attribution graphs~\citep{wang2023interpretability,nanda2023attribution} to get a baseline understanding of how Qwen3-1.7B performed various tasks and when outputs are crystallized.
Regarding attribution (Figure~\ref{fig:penguin_logit_diff}), ET-Name and ET-Number appear to follow a similar algorithm put out by \citet{prakash2024finetuning}, where the queried token is ``pulled'' out in the early layers for processing.
The late layers then pull out the answer token and promote that as the final answer.
NC is unique in that it does not require entities to be formed at all.
The only requirement is numbers, so just the numbers get affected by attribution differences.
ET-NC maintains the number longer within its own logits, indicating that it is pulled out in the middle layers for numerical comparison rather than earlier on for entity tracking.
Otherwise, the overall algorithm appears similar to entity tracking, where the relevant name is pulled out in the late layers after the numbers are processed earlier in a more sophisticated algorithm.

The logit lens analysis (Figure~\ref{fig:logitlens_qwen17}) gives an overview of when final answers are solidified.
Here it is interesting to note that numerical and letter/MCQ outputs are prioritized and show up earlier.
Objects and names begin showing up in later layers.
This suggests that output formation happens in different layers and that the correct answer is ``promoted''~\citep{geva2022transformer} afterward.
Numeric answers show up earlier as a sort of ``first-class citizen'', perhaps as a result of fine-tuning encouraging numerical answers to be developed earlier so their answers can be iterated on by later layers.
Numeric answers and name-based answers all begin forming within their own layers, which gave rise to the hypothesis that later circuit layers are responsible for the formation and propagation of an output format.

\subsection{Box output adopts a multiple choice pattern}
\label{sub:box_mcqa}

One highlight of the box tracking (Box-BT) subtask in Figure~\ref{fig:logitlens_qwen17} is that output starts forming in layer 19, shown by the slight increase.
This is because the model starts by predicting the multiple-choice standard A/B/C/D before transitioning to the ``different symbol space'' uncovered by \citet{wiegreffe2025answer} for multiple-choice.
The subtask requests the model output the box-letter name of a box given an object (Box D/A/Z/S), and such a prediction is formed in layer 21.
We find that, for layer 19, A/B/C/D is appears 72\% of the top-3 decoded tokens for the ET-Box task (82.7\% for layer 20).
So, if the actual answer happens to be in A/B/C/D, then it shows up in Qwen's aggregated results.
As a result of similar output format to MCQA, an entity tracking task is able to adopt a similar output mechanism despite being a different task.
Comparison with the MC circuit should be done to provide causal backing to this hypothesis.

\section{Behavioral Analysis for other models}
\label{app:other_models}

\begin{figure*}
    \centering
    \includegraphics[width=\textwidth]{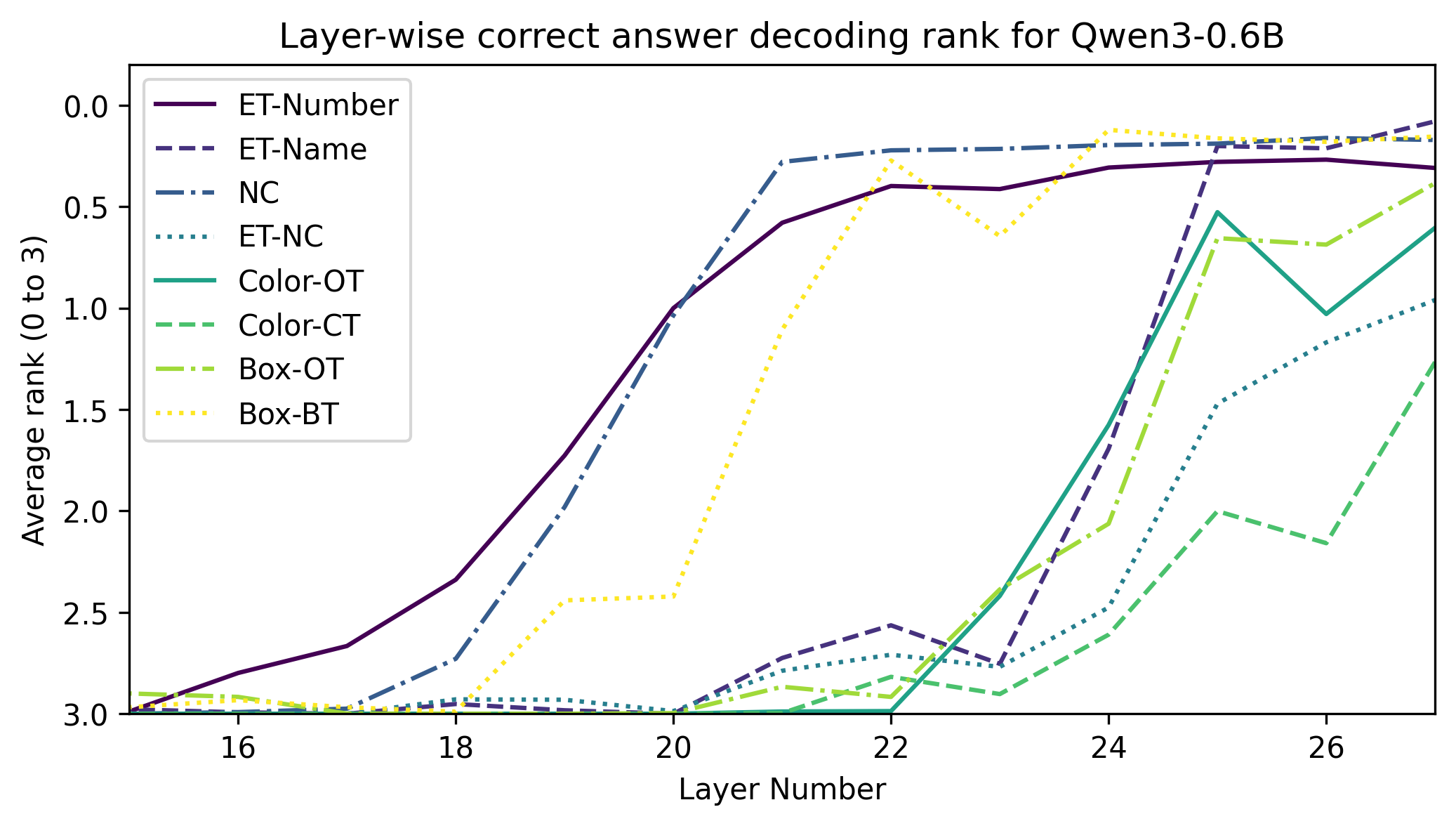}
    \caption{
    Logit lens top-3 overview for Qwen3-0.6B, akin to Figure~\ref{fig:logitlens_qwen17}.
    The pattern here is similar to the Qwen3-1.7B, with digits and letters having first-class decodability.
    The other output types are more closely linked together, suggesting an overlap in mechanism.
    }
    \label{fig:logitlens_qwen06}
\end{figure*}

\begin{figure*}
    \centering
    \includegraphics[width=\textwidth]{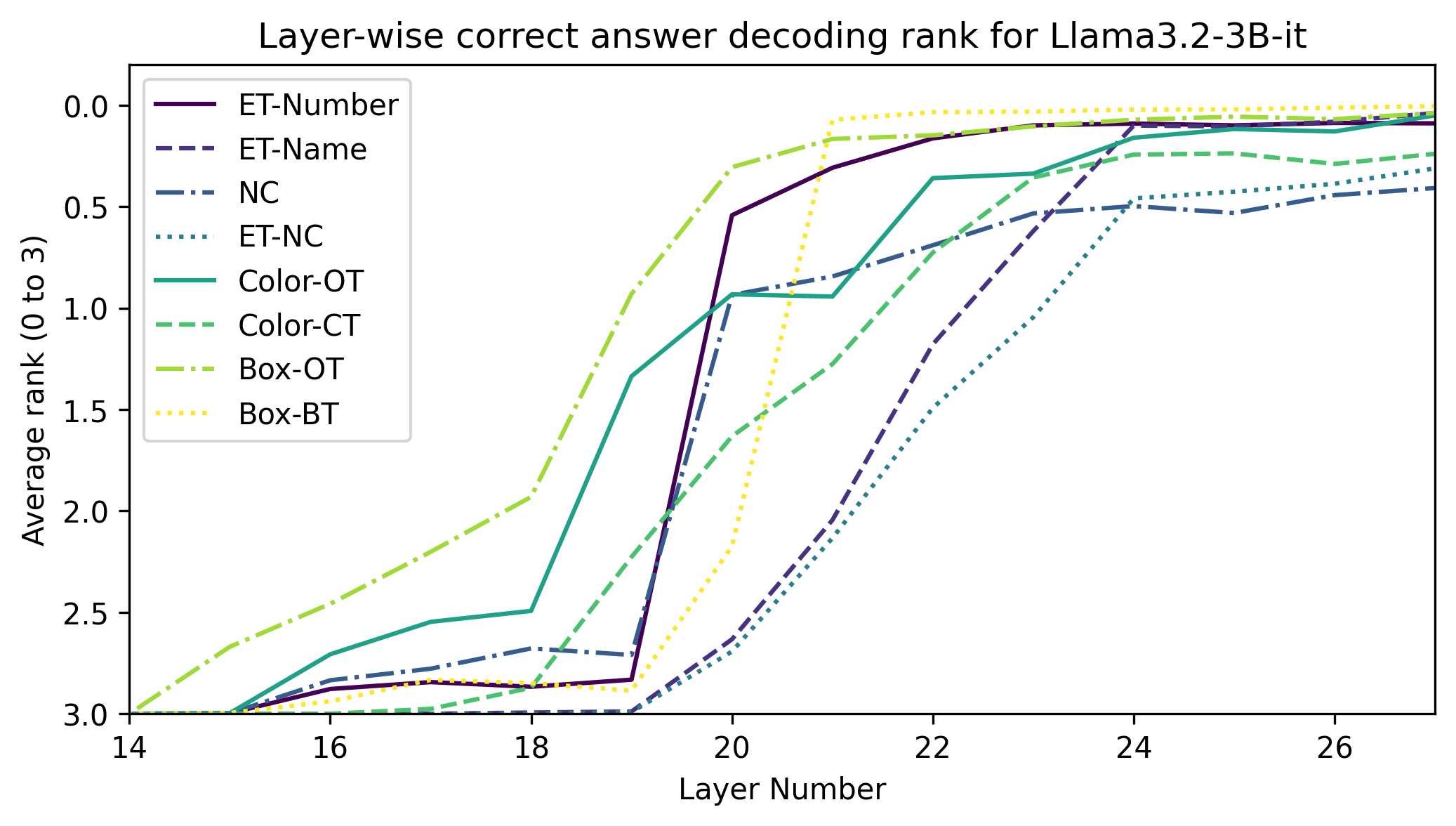}
    \caption{
    Logit lens top-3 overview for Llama3.2-3B-it, akin to Figures~\ref{fig:logitlens_qwen17} and~\ref{fig:logitlens_qwen06}
    Unlike the Qwen family, digits and letters are not first-class citizens and rise between layers 19--21 alongside other tasks.
    Name-oriented outputs are still left to fully form later between layers 19--24, but most other answers are well established by layer 22 and begin rising layer 18.
    Object-oriented tasks (OT) 
    }
    \label{fig:logitlens_llama}
\end{figure*}

We attempt some degree of generalization by performing a behavioral logit lens~\citep{nostalgebraist2020interpreting} analysis of Qwen3-0.6B (Figure~\ref{fig:logitlens_qwen06}) and Llama3.2-3B-it (Figure~\ref{fig:logitlens_llama}).
This is to see if similar patterns of answer formation appear in these models.

Logit lens for Qwen3-0.6B shows a similar layer-wise separation between numbers/MCQA (formation at layer ~19) and other output (formation at layer ~24 of 27).
This suggests that there is a uniqueness in the Qwen3 training process that encourages numerical answers to be developed earlier.
String output is more an afterthought, particularly when there are only 0.6B parameters to work with, which would make a task like ET-NC challenging.

Llama3.2-3B-it has a more unique logit lens view, with all the outputs largely forming within ~3 layers.
There is no separation here like in the case of Qwen, suggesting different training regimes that have answers be formed differently.
Llama does not ``push'' the production of STEM-related output back, potentially suggesting a difference in behavior of the final few layers in circuit analysis.

\section{Aggregated Circuit Details}

\begin{figure*}[hbt!]
    \centering
    \includegraphics[width=0.9\linewidth]{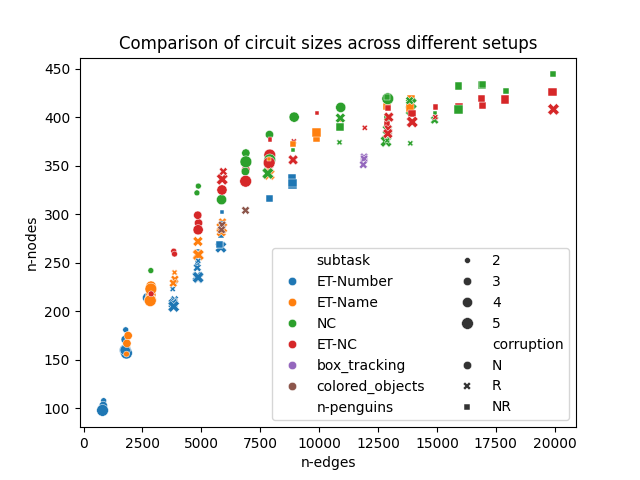}
    \caption{
        Normalized faithfulness scores for circuits of particular subtask, penguin count, and characteristic.
        This was calculated using circuits of size 20k edges and decreasing the count by 1k until a faithfulness of 0.05 is reached.
    }
    \label{fig:circuit_size}
\end{figure*}

\begin{table}
    \centering
    \begin{tabular}{lrr}
    \toprule
    Task sizes & n-nodes & n-edges \\
    \midrule
    ET-Name & 271.08 & 5197.58 \\
    ET-Number & 229.75 & 4420.25 \\
    NC & 388.92 & 12708.42 \\
    ET-NC & 379.92 & 11845.75 \\
    Boxes & 355.67 & 11896.67 \\
    Colors & 292.33 & 6205.00 \\
    \bottomrule
    \end{tabular}
    \caption{
    Average circuit size per task.
    }
    \label{tab:task_size}
\end{table}

\begin{table}[]
    \centering
    \begin{tabular}{lrr}
    \toprule
    n-penguins & n-edges & n-nodes \\
    \midrule
    2 & 6591 & 294 \\
    3 & 7993 & 310 \\
    4 & 8566 & 323 \\
    5 & 9236 & 328 \\
    \bottomrule
    \end{tabular}
    \caption{
        Table of average penguin circuit sizes grouped by penguin count.
    }
    \label{tab:npenguins_size}
\end{table}

\begin{figure*}[hbt!]
    \centering
    \includegraphics[width=0.9\linewidth]{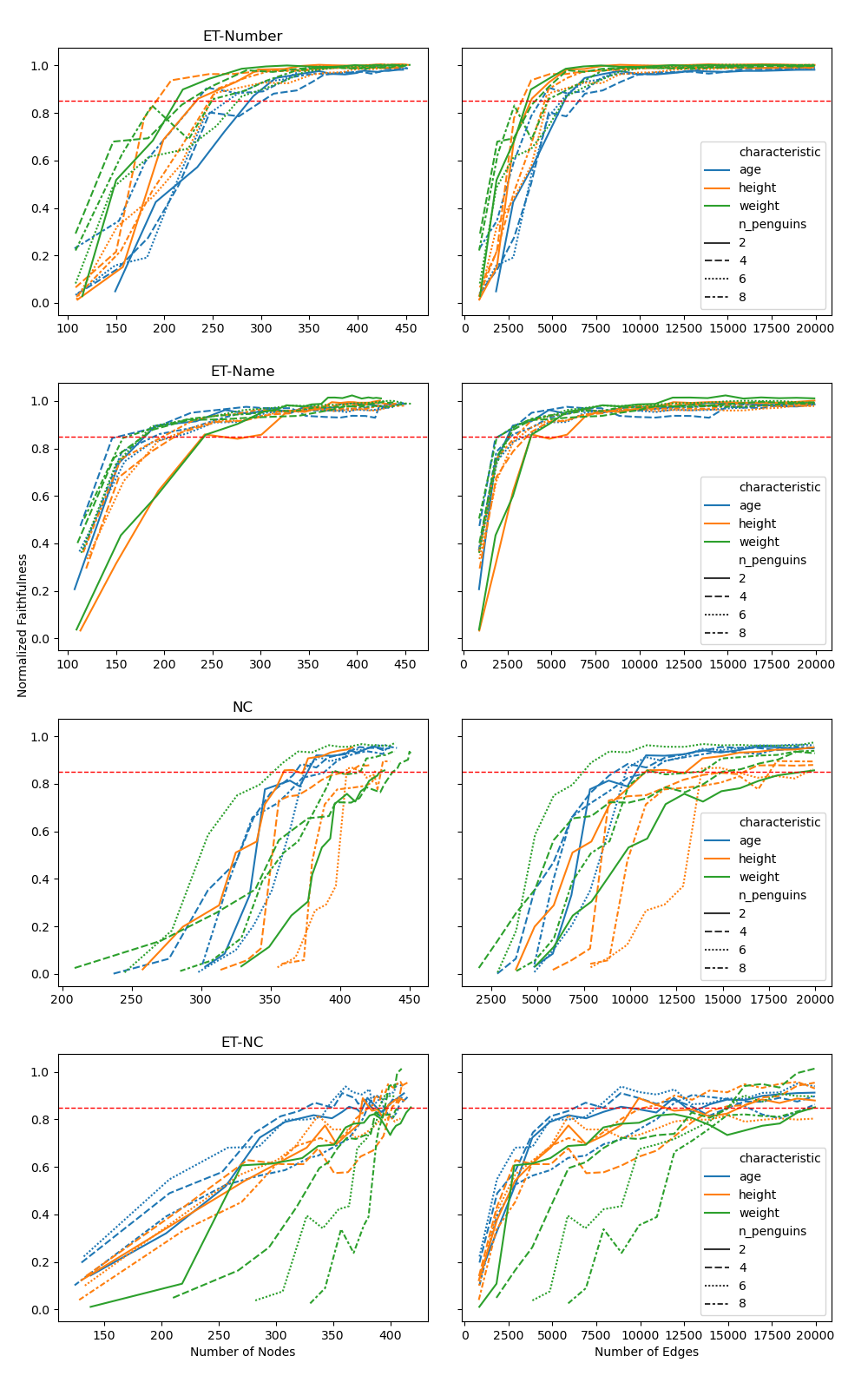}
    \caption{
        Normalized faithfulness scores for circuits of particular subtask, penguin count, and characteristic.
        This was calculated using circuits of size 20k edges and decreasing the count by 1k until a faithfulness of 0.05 is reached.
    }
    \label{fig:faithfulness_overall}
\end{figure*}

Before giving a cross-circuit analysis, we first analyzed circuits for differences in sizes across categories.
First, we plotted the node and edge count of each circuit (Figure~\ref{fig:circuit_size}) to get an idea of which subtasks, penguin counts, and corruptions resulted in the largest increase in size.
We found that N-corruption ET-penguin tasks are the smallest, with NC and ET-NC R and NR corruptions of high penguin counts consisting the biggest circuits.
We also graphed faithfulness as a function of edge/node count (Figure~\ref{fig:faithfulness_overall}).
ET-penguin quickly rose to the top.
NC had a similar rapid rise, though later on.
ET-NC was shakiest, with many circuits hovering around the 0.85 faithfulness threshold and generally taking a while to rise.

Looking at particular tasks (Table~\ref{tab:task_size}), it is confirmed that ET-Name and ET-Number are the smallest, with Number noticeably being smaller.
NC and ET-NC end up being the highest, with NC ending up slightly bigger in Qwen3-1.7B.
The boxes and color circuits end up higher than the rest of the ET circuits.
This is possibly due to the boxed objects using a much stranger letter-based convention in its setup, while colors are only slightly more complicated.

\begin{figure*}
    \centering
    \includegraphics[width=\textwidth]{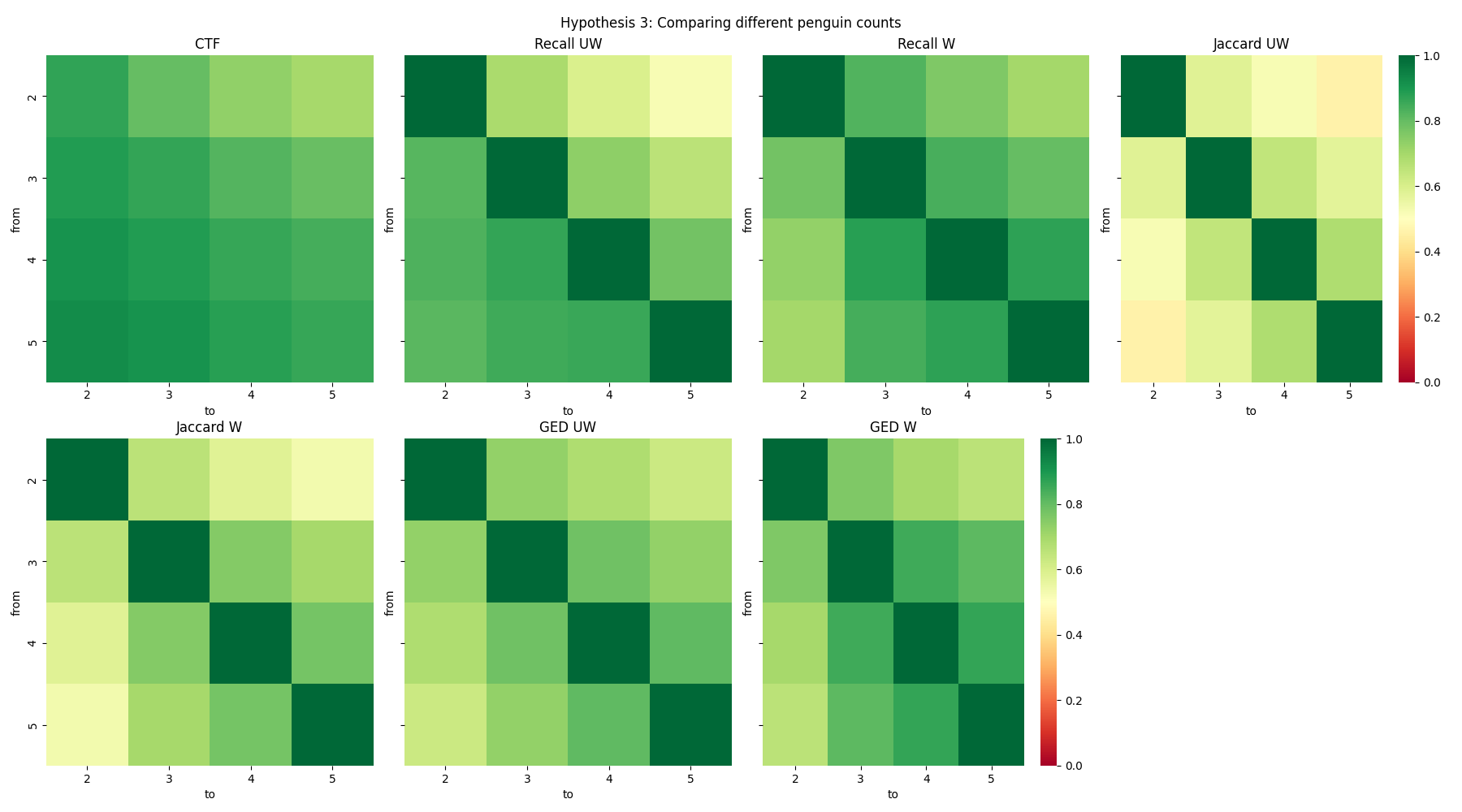}
    \caption{
    Comparison of cross-task faithfulness to various overlap types for H3.
    A circuit for a particular penguin count (y-axis) is applied to a task of a different count (x axis).
    Recall is the most helpful here due to being one-directional 
    }
    \label{fig:h3_overall_overlaps}
\end{figure*}

Looking at how penguin count affects circuit size (Table~\ref{tab:npenguins_size}), circuits representing task variants with more entities have more nodes and edges.
This goes alongside the analysis of \citet{nainani2024adaptive}, wherein circuits stayed consistent for variants of IOI involving increasing amounts of indirect objects (IOI, DoubleIOI, and TripleIOI), only adding a few edges to account for additional indirect objects.
Similarly, it appears that circuits representing additional entities increase in node/edge ``scaffolding'' to be able to process additional entities.
Additional analysis is provided in Figure~\ref{fig:h3_overall_overlaps}), where circuits containing more entities perform better on the task variants containing fewer entities.

\section{Correlation analysis details}
\label{app:correlation_details}

We retain 138 of 144 count pairs, 92 of 96 characteristic pairs, and all 24 ET-Name/ET-Number pairs under R-corruption, using existing CTF measurements and the weighted-recall definition in Section~\ref{sub:overlap_faithfulness_description}.
The two-penguin NC weight circuit contains three infinite attribution scores, so its six count and four characteristic comparisons are excluded from all six metrics.

\section{Overlap-CTF comparisons across pairwise comparisons}
\label{app:r_comparisons}

\begin{table*}
    \centering
    \begin{tabular}{llrrrrrrr}
        \toprule
        Circuit & Penguins Task & CTF  & \multicolumn{2}{c}{Recall} & \multicolumn{2}{c}{IoU} & \multicolumn{2}{c}{GED}                      \\
                              &      &      &                        UW  & W                       & UW                      & W    & UW   & W    \\
        \midrule
        ET-Name & ET-Number & 0.05 & 0.64 & 0.56 & 0.41 & 0.19 & 0.58 & 0.29 \\
        ET-Number & ET-Name & 0.57 & 0.55 & 0.22 & - & - & - & - \\
        \midrule
        ET-NC & ET-Number & 0.08 & 0.60 & 0.50 & 0.20 & 0.12 & 0.33 & 0.19 \\
        ET-NC & ET-Name & 0.24 & 0.67 & 0.50 & 0.26 & 0.25 & 0.41 & 0.37 \\
        ET-NC & NC & 0.67 & 0.48 & 0.43 & 0.32 & 0.14 & 0.48 & 0.18 \\
        \midrule
        NC & ET-Number & 0.06 & 0.70 & 0.61 & 0.22 & 0.29 & 0.36 & 0.40 \\
        NC & ET-Name & 0.10 & 0.61 & 0.22 & 0.21 & 0.14 & 0.35 & 0.19 \\
        NC & ET-NC & 0.40 & 0.54 & 0.21 & 0.32 & 0.14 & 0.48 & 0.18 \\
        \midrule
        age & height & 0.86 & 0.78 & 0.81 & - & - & - & - \\
        height & age & 0.84 & 0.73 & 0.78 & 0.59 & 0.66 & 0.73 & 0.78 \\
        age & weight & 0.81 & 0.73 & 0.72 & - & - & - & - \\
        weight & age & 0.85 & 0.70 & 0.75 & 0.53 & 0.57 & 0.69 & 0.68 \\
        height & weight & 0.79 & 0.72 & 0.73 & - & - & - & - \\
        weight & height & 0.85 & 0.75 & 0.79 & 0.58 & 0.61 & 0.72 & 0.71 \\
        \bottomrule
    \end{tabular}
    \caption{
        Overlap measures between the circuits (0.85 faithfulness, averaged across all instances of pairwise comparisons).
        Columns represent a circuit being applied to a task, measured by cross-task faithfulness and unweighted/weighted recall, Jaccard similarity (IoU), and graph edit distance (GED).
        Repeated bi-directional metrics are crossed out.
        ET-Number performs better on ET-Name than vice versa, despite ET-Name being larger.
        ET-NC is able to perform ET-Name and NC, with weighted metrics highlighting ET-Name.
        NC can perform ET-NC and is incapable of performing any ET tasks, in part because entity formation is not required for the task.
        Characteristics can replicate each other, showing low-ish overlap to be superfluous.
        Weighted metrics being higher than unweighted suggests the most important metrics are captured.
    }
    \label{tab:r_summary_overlaps_overall}
\end{table*}

The following is a high-level analysis of a few aggregated pairwise analyses of the R-corruption in the penguins task suite (Table~\ref{tab:r_summary_overlaps_overall}).
Aggregation is performed by taking the average of every pair of circuits where the only difference is in the one differing item.
The ET-Name$\leftrightarrow$ET-Number comparison demonstrates the lack of correlation between CTF and overlap that motivated our layer-wise analysis.
ET-Name generally contains more of ET-Number but is less performant on it.
Next, the NC tasks are only performant on themselves, as just the NC behavior is captured.
However, same-output affinities are visible for overlap from ET-NC$\rightarrow$ET-Name and NC$\rightarrow$ET-Number.

\begin{figure*}
    \centering
    \includegraphics[width=\textwidth]{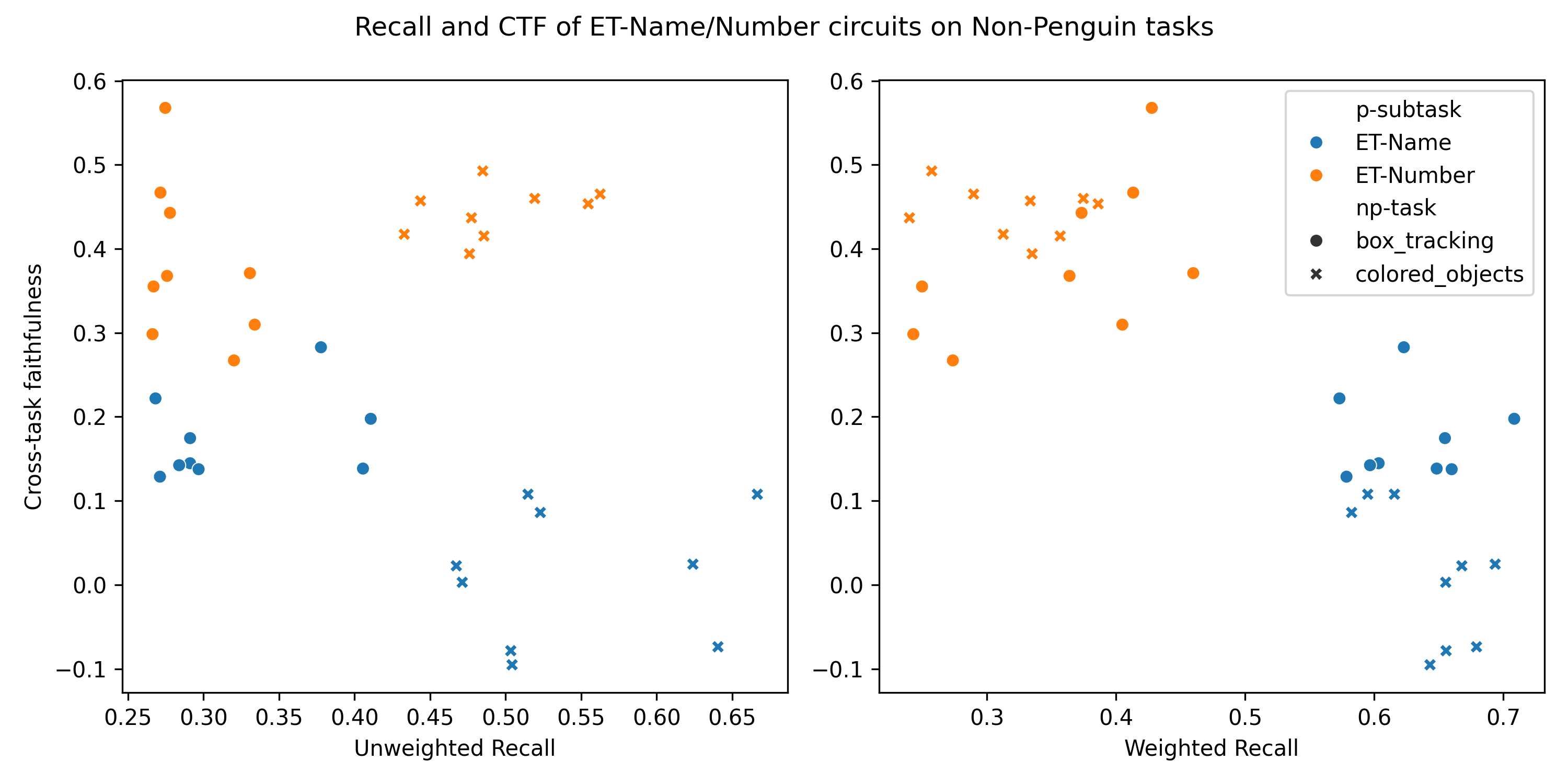}
    \includegraphics[width=\textwidth]{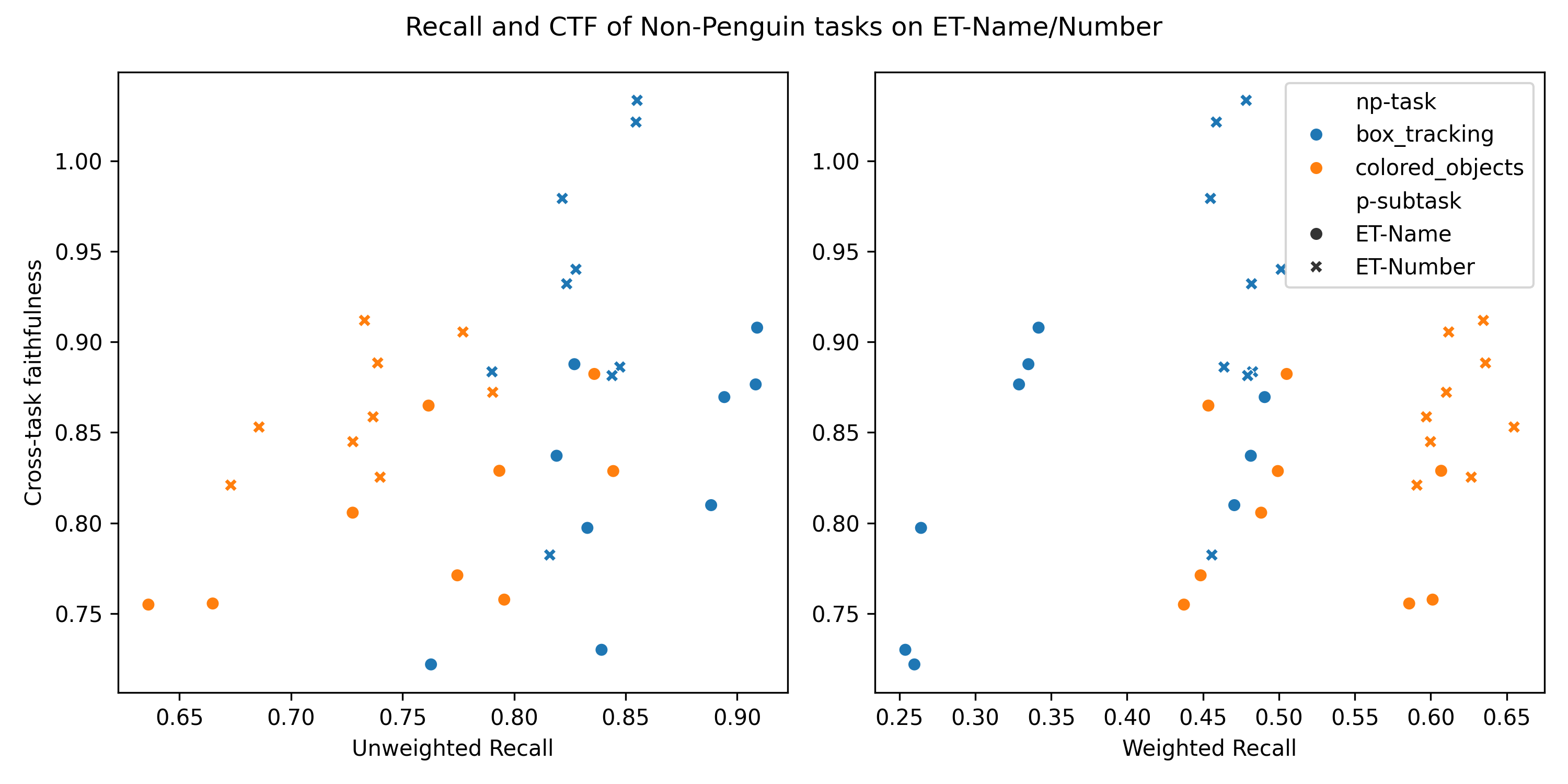}
    \caption{
        Recall and cross-task faithfulness (CTF) of 3-penguin ET-Name/Number on colored and boxed objects (top) and vice versa (bottom).
        The larger non-penguin circuits tend to perform better on the penguin ET circuits.
        Weighted recall suggests that the boxed circuit focuses on different activations compared to ET-Name.
        Even though Box tracking contains more of ET-Name on account of being larger, it is ultimately a larger circuit with more going on compared in different places compared to ET-Name
        }
    \label{fig:scatter_recall_ctf_p_np}
\end{figure*}

\begin{figure*}
    \centering
    \includegraphics[width=\textwidth]{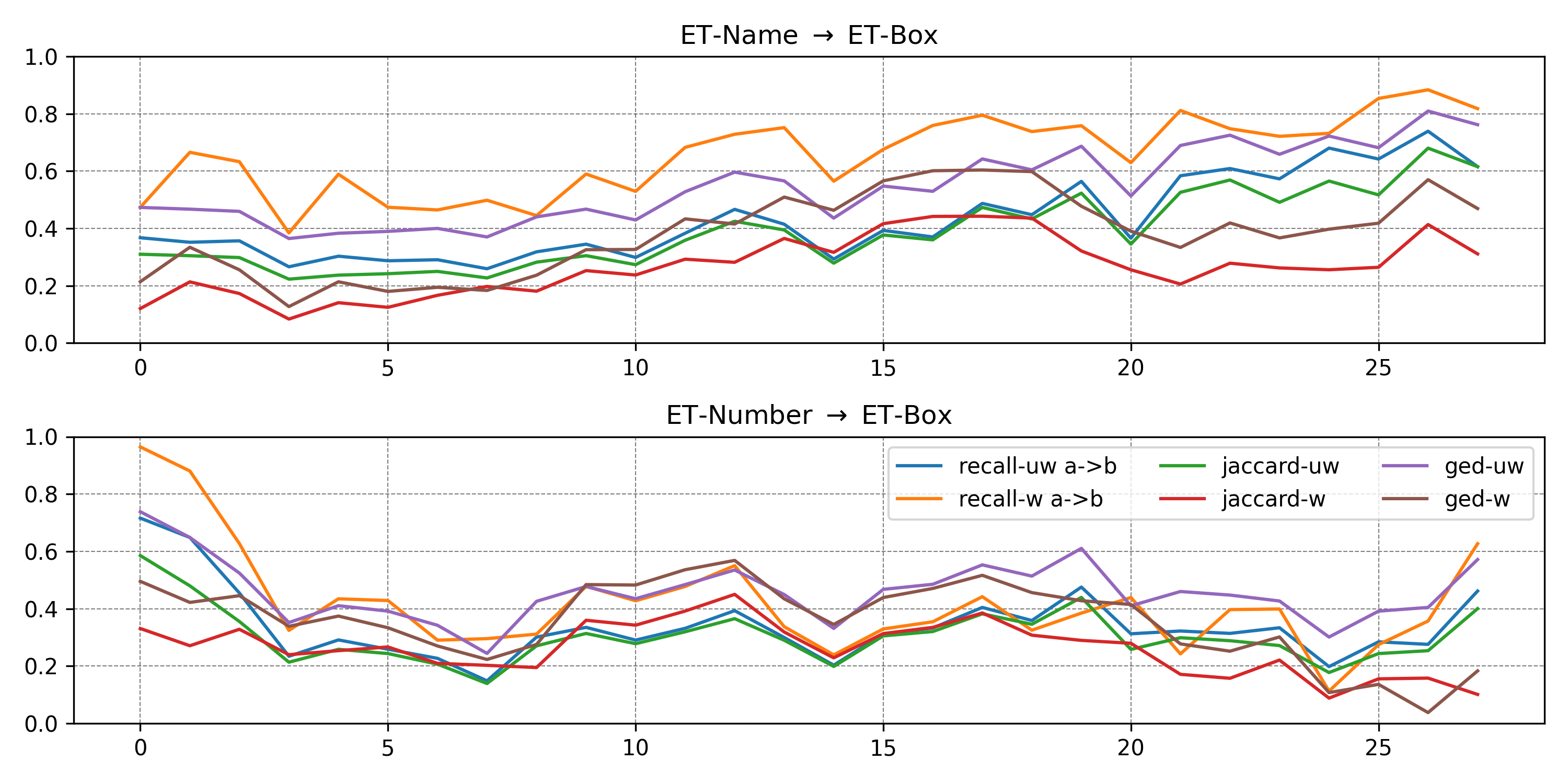}
    \includegraphics[width=\textwidth]{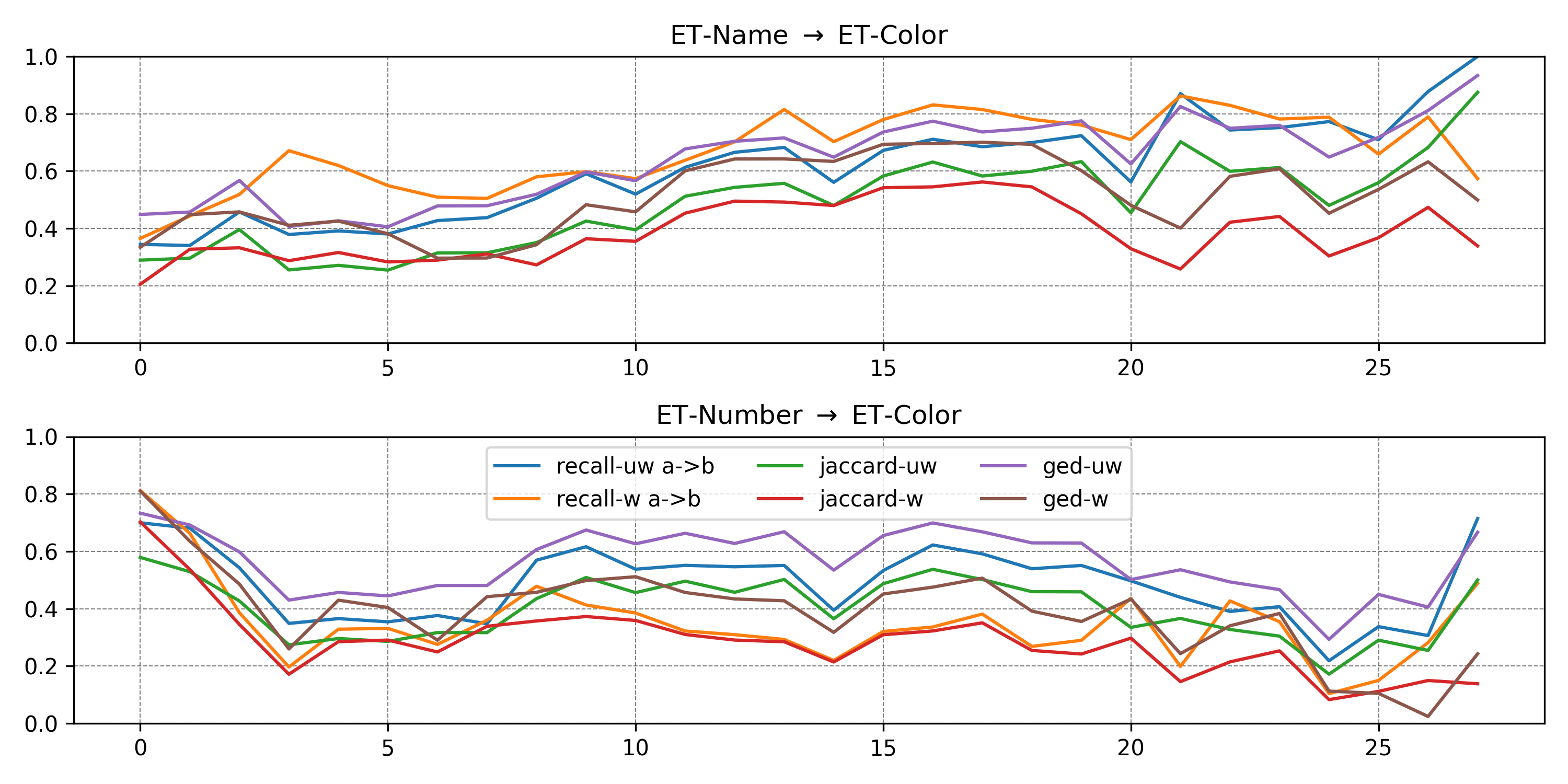}
    \caption{
        A layerwise analysis comparing penguin Entity Tracking with non-penguin Entity Tracking.
        It can be seen that ET-Name generally has higher overlap on other non-penguin tasks compared to ET-Number.
        ET-Number, however, contains more of the first couple of layers, which is why it is more capable of replating non-penguin tasks.
    }
    \label{fig:layerwise_p_np}
\end{figure*}

Figure~\ref{fig:scatter_recall_ctf_p_np} provides a look comparing penguin ET to non-penguin ET and vice versa.
The top row gives another look at how ET-Name has higher recall on non-penguin ET but has lower recall.
The bottom row shows that the non-penguin ET tasks largely replicate the penguin ET tasks.
In effect, the within-ET recall-CTF exists with the exception of ET-Name on everything else.
The layer-wise early-layer discrepancy discussed in Section~\ref{sec:results} can be seen here in Figures~\ref{fig:scatter_recall_ctf_p_np} and \ref{fig:layerwise_p_np}.
Overall, ET-Name has more of other ET circuits than ET-Number, but because ET-Number contains the first two layers of other ET tasks, it is better able to replicate them despite lower overlap.

\section{Circuit differences across corruptions}
\label{app:corruption_circuit_differences}

A brief overview of CTF and overlap differences across other corruptions.
This shows a massive difference in CTF when considering what is being corrupted.

\subsection{N Corruption}
\label{app:n_corruption}

\begin{table*}%
    \centering
    \begin{tabular}{llrrrrrrr}
        \toprule
        Circuit & Penguins Task & CTF  & \multicolumn{2}{c}{Recall} & \multicolumn{2}{c}{IoU} & \multicolumn{2}{c}{GED}                      \\
                                  &      &      &                        UW  & W                       & UW                      & W    & UW   & W    \\
        \midrule
        ET-Name & ET-Number & 0.74 & 0.60 & 0.57 & 0.26 & 0.20 & 0.41 & 0.30 \\
        ET-Number & ET-Name & 0.05 & 0.32 & 0.23 & - & - & - & - \\
        \midrule
        ET-NC & ET-Number & 0.82 & 0.74 & 0.55 & 0.17 & 0.21 & 0.28 & 0.32 \\
        ET-NC & ET-Name & 0.90 & 0.90 & 0.72 & 0.38 & 0.61 & 0.55 & 0.75 \\
        ET-NC & NC & 0.66 & 0.46 & 0.57 & 0.33 & 0.21 & 0.50 & 0.31 \\
        \midrule
        NC & ET-Number & 0.93 & 0.92 & 0.73 & 0.18 & 0.57 & 0.30 & 0.71 \\
        NC & ET-Name & 0.38 & 0.64 & 0.21 & 0.20 & 0.17 & 0.33 & 0.26 \\
        NC & ET-NC & 0.32 & 0.57 & 0.26 & 0.33 & 0.21 & 0.50 & 0.31 \\
        \midrule
        age & height & 0.89 & 0.86 & 0.90 & - & - & - & - \\
        height & age & 0.82 & 0.62 & 0.82 & 0.55 & 0.75 & 0.70 & 0.85 \\
        age & weight & 0.89 & 0.86 & 0.89 & - & - & - & - \\
        weight & age & 0.83 & 0.63 & 0.85 & 0.56 & 0.77 & 0.71 & 0.86 \\
        height & weight & 0.86 & 0.76 & 0.85 & - & - & - & - \\
        weight & height & 0.87 & 0.78 & 0.89 & 0.61 & 0.77 & 0.75 & 0.86 \\
        \bottomrule
    \end{tabular}
    \caption{
    N-corruption overlap and CTF comparison.
    Unlike with the R-corruption (Table~\ref{tab:r_summary_overlaps_overall}), ET-Name is able to perform ET-Number and NC-family tasks are capable of performing ET tasks better.
    }
    \label{tab:n_summary_overlaps_overall}
\end{table*}

The N-corruptions are about maintaining an index and only changing around the entities being created (Table~\ref{tab:n_summary_overlaps_overall}).
The former can be explained by a general capture of how entities are created, without relying on the mechanism where ET-Name changes early layers compared to ET-Number.
The NC$\rightarrow$ET comparison can be explained by circuit sizes:
N-corruption NC circuits do not change much compared to ET, suggesting that a likely change in index while retaining the ability of numerical comparison, despite there being no change between largest/smallest.
Fuller NC circuits and lackluster ET circuits would explain why NC is able to perform ET in this environment.
Comparing characteristics remains high across the board.

\subsection{NR Corruption}
\label{app:nr_corruption}

\begin{table*}%
    \centering
    \begin{tabular}{llrrrrrrr}
        \toprule
        Circuit & Penguins Task & CTF  & \multicolumn{2}{c}{Recall} & \multicolumn{2}{c}{IoU} & \multicolumn{2}{c}{GED}                      \\
                                  &      &      &                        UW  & W                       & UW                      & W    & UW   & W    \\
        \midrule
        ET-Name & ET-Number & 0.68 & 0.69                       & 0.66                    & -                    & - & - & - \\
        ET-Number & ET-Name & 0.36 & 0.47                       & 0.29                  & 0.39                    & 0.26 & 0.56 & 0.37 \\
        \midrule
        ET-NC & ET-Number    & 0.41 & 0.60                       & 0.59                    & 0.24                    & 0.19 & 0.39 & 0.28 \\
        ET-NC & ET-Name      & 0.70 & 0.64                       & 0.65                    & 0.36                    & 0.41 & 0.53 & 0.55 \\
        ET-NC & NC           & 0.65 & 0.51                       & 0.34                    & 0.34                    & 0.19 & 0.51 & 0.25 \\
        \midrule
        NC & ET-Number      & 0.49 & 0.67                       & 0.64                    & 0.27                    & 0.32 & 0.42 & 0.43 \\
        NC & ET-Name        & 0.33 & 0.55                       & 0.29                    & 0.29                    & 0.18 & 0.45 & 0.24 \\
        NC & ET-NC          & 0.37 & 0.52                       & 0.28                    & 0.34                    & 0.19 & 0.51 & 0.25 \\
        \midrule
        age & height & 0.87 & 0.75 & 0.85 & - & - & - & - \\
        height & age & 0.84 & 0.74 & 0.78 & 0.59 & 0.69 & 0.74 & 0.80 \\
        age & weight & 0.87 & 0.74 & 0.78 & - & - & - & - \\
        weight & age & 0.85 & 0.70 & 0.79 & 0.56 & 0.64 & 0.71 & 0.74 \\
        height & weight & 0.85 & 0.75 & 0.76 & - & - & - & - \\
        weight & height & 0.86 & 0.72 & 0.83 & 0.58 & 0.65 & 0.73 & 0.75 \\
        \bottomrule
    \end{tabular}
    \caption{
        NR-corruption overlap and CTF comparison.
        This corruption of ``everything'' provides a balanced best of both worlds where all parts of circuits are captured.
        ET-Name and ET-Number are both capable of capturing each other, corresponding to CTF.
        The NC$\rightarrow$ET comparison shows the affinity toward similar output, while maintaining a small bump when comparing within NC.
    }
    \label{tab:nr_summary_overlaps_overall}
\end{table*}

As claimed in Subsection~\ref{sub:penguins_task}, the NR-corruptions is meant to be a ``best of both worlds'' that captures the entire penguin circuit mechanism, from entity formation to selection (Table~\ref{tab:nr_summary_overlaps_overall}).
Unlike for N or R corruptions, the NR ET-name$\leftrightarrow$ET-Number comparison is more sensible, with CTF correlating with recall.
The within-NC comparison is somewhat high due to common mechanisms (except for ET-NC also including entity formation), while the NC$\rightarrow$ET comparison maintains the affinity toward the same output.
The characteristics comparison here remains high.

\end{document}